\documentclass{article} %
\usepackage{colm2024_conference}

\usepackage{booktabs}
\usepackage{graphicx}
\usepackage{enumitem}
\usepackage{wrapfig}
\usepackage{algorithm}
\usepackage{algpseudocode}

\usepackage{microtype}
\usepackage{listings}
\usepackage{amsmath}
\usepackage{amsfonts}
\usepackage{colortbl}
\usepackage[utf8]{inputenc}
\definecolor{lightgray}{rgb}{0.9,0.9,0.9}
\usepackage{caption}
\usepackage{subcaption}
\usepackage{xcolor}
\usepackage{setspace}
\usepackage{url}
\usepackage{multirow}
\usepackage{colortbl}
\usepackage{tabularx}
\usepackage{blindtext}
\usepackage{pgfplots}
\pgfplotsset{compat=1.18}  
\usepackage{tikz}
\usetikzlibrary{er,positioning,bayesnet}
\usepackage{makecell}
\usepackage{tipa}
\usepackage{siunitx}
\usepackage{nicefrac}
\usepackage{tocloft}
\usepackage{listings}
\usepackage[raster,skins]{tcolorbox} %
\usepackage{xltabular}
\usepackage{adjustbox}
\usepackage{xurl}
\usepackage[normalem]{ulem}
\useunder{\uline}{\ul}{}
\usepackage{xspace}

\usepackage{amsmath,amsfonts,bm}

\def\eqref#1{equation~\ref{#1}}

\def\1{\bm{1}}

\DeclareMathAlphabet{\mathsfit}{\encodingdefault}{\sfdefault}{m}{sl}
\SetMathAlphabet{\mathsfit}{bold}{\encodingdefault}{\sfdefault}{bx}{n}

\newcommand*\justify{%
  \fontdimen2\font=0.4em%
  \fontdimen3\font=0.2em%
  \fontdimen4\font=0.1em%
  \fontdimen7\font=0.1em%
  \hyphenchar\font=`\-%
}

\renewcommand{\texttt}[1]{%
  \begingroup
  \ttfamily
  \begingroup\lccode`~=`/\lowercase{\endgroup\def~}{/\discretionary{}{}{}}%
  \begingroup\lccode`~=`[\lowercase{\endgroup\def~}{[\discretionary{}{}{}}%
  \begingroup\lccode`~=`.\lowercase{\endgroup\def~}{.\discretionary{}{}{}}%
  \catcode`/=\active\catcode`[=\active\catcode`.=\active
  \justify\scantokens{#1\noexpand}%
  \endgroup
}

\NewDocumentEnvironment{steeringbox}{+m}{%
    \begin{tikzpicture}
        \node[rounded corners, draw] (m) {
            \begin{minipage}{0.97\linewidth}
                \centering
                \begin{tabular}{>{\columncolor{orange!20}}p{0.97\linewidth}} 
                    #1
                \end{tabular}
            \end{minipage}
        };
    \end{tikzpicture}
}{}

\NewDocumentEnvironment{steeringbox1}{+m +m +m}{%
    \begin{tikzpicture}
        \node[rounded corners, draw] (m) {
            \begin{minipage}{0.97\linewidth}
            \centering
                {
                \small
                \begin{tabular}{p{0.97\linewidth}} %
                    #1
                \end{tabular}
                }
                \vspace{0.01cm} %
                
                {\small
                \begin{tabular}{>{\columncolor{orange!20}}p{0.97\linewidth}} %
                    #2
                \end{tabular}
                }
                \vspace{0.01cm} %
                
                {\small \begin{tabular}{>{\columncolor{blue!10}}p{0.97\linewidth}} %
                    #3
                \end{tabular}
                }
            \end{minipage}
        };
    \end{tikzpicture}
}{}

\definecolor{lightgray}{gray}{0.95} %
\definecolor{darkgreen}{RGB}{0, 100, 0}  %
\title{Uni-MemRSI: Recursive Self-Improvement through Generalizable Memory for Robot-Use Agents} 
\author{
Zefan Feng\(^{1,2,\dagger}\), Yaoyu Yang\(^{1,3,\dagger}\), Tianqi Ni\(^{1,4,\dagger}\),
Zhi Tao\(^{1}\), Sifan Zhou\(^{1,*,\ddagger}\), Fengyu Yang\(^{1,*}\) \\[4pt]
\(^{1}\)Unix AI,
\(^{2}\)Harbin Institute of Technology,
\(^{3}\)Zhejiang University,
\(^{4}\)Southeast University \\
\texttt{\{steven.zhou, fred.yang@\}unix-group.ai} \\[4pt]
\footnotesize
\(^{\dagger}\) Equal contribution. 
\(^{*}\) Corresponding author. 
\(^{\ddagger}\) Project Leader. \\[2pt]
}

\begin{document}

\maketitle
\vspace*{-10mm} 
\begingroup
\setlength{\topsep}{0pt}
\setlength{\partopsep}{0pt}
\begin{center}
    \href{https://upstream001.github.io/Uni-MemRSI-page/}{%
        \textcolor{blue!60!black}{%
            \tikz[baseline=-0.6ex, x=1em, y=1em, line width=0.45pt]{%
                \draw (0,0) circle[radius=0.5];
                \draw (0,0) ellipse[x radius=0.23, y radius=0.5];
                \draw (-0.5,0) -- (0.5,0);
            }\enspace\textbf{Project Page}}}
\end{center}
\vspace{-4mm}
\begin{figure}[H]
    \centering
    \captionsetup{skip=2pt}
    \includegraphics[width=\linewidth]{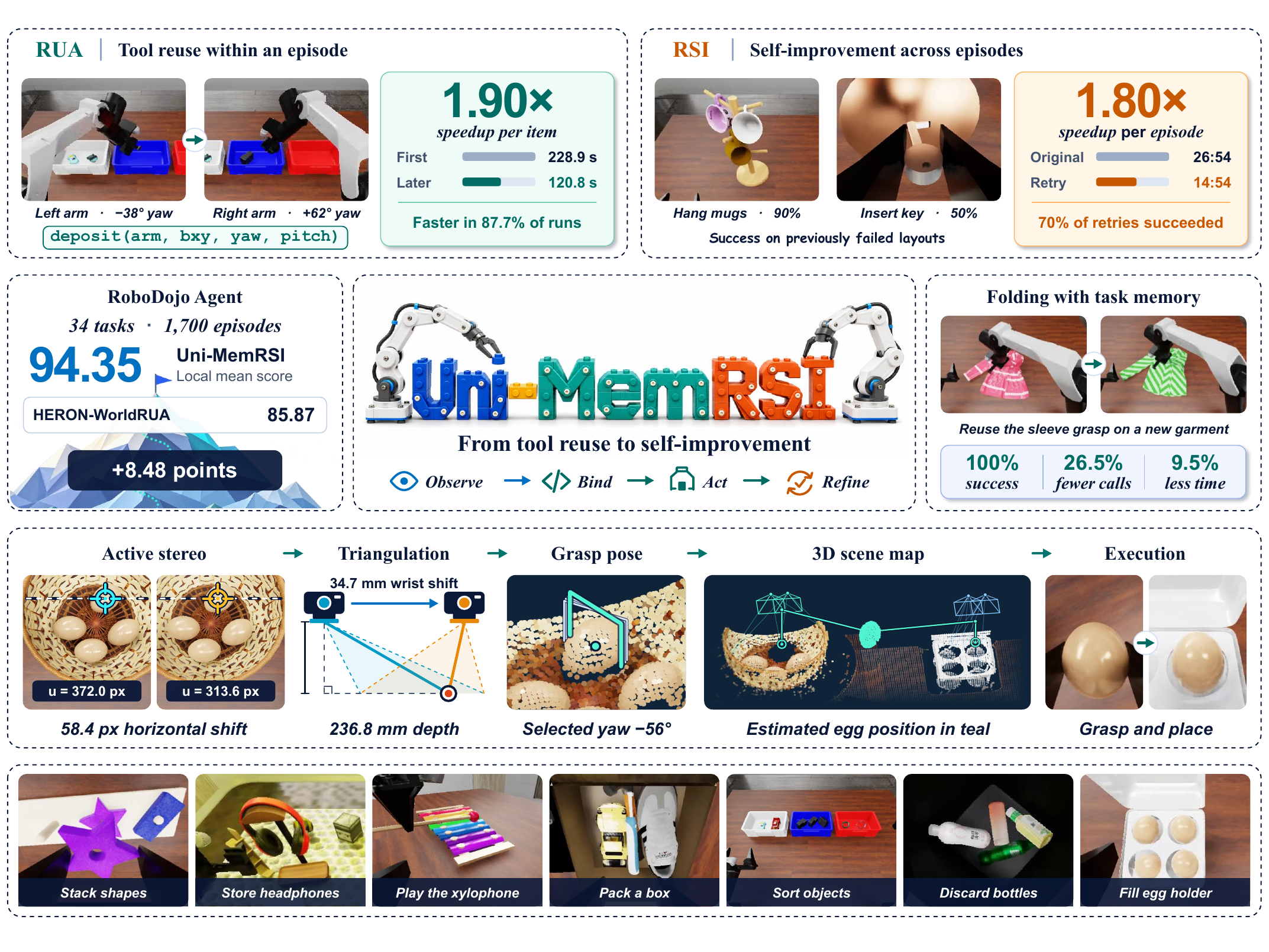}
    \label{fig:uni_memrsi_teaser}
    \vspace{-2mm}
\end{figure}

\begin{abstract}
Robot-use agents can generate manipulation programs from visual observations, but repeated execution across changing layouts requires recovering useful procedures without replaying stale scene coordinates. Control logic and execution checks can remain applicable even when target poses and gripper orientations change. We introduce Uni-MemRSI, a framework for non-parametric recursive self-improvement that separates reusable manipulation tools from scene-dependent parameter binding. Within an episode, an Astra planner composes and revises parameterized tools in a persistent Python session, while multiview geometry grounds their arguments in current observations. Across episodes of the same task, MemRSI retains the latest successful workflow and its tools alongside a separate failure diagnosis. The planner rebinds execution parameters to each new scene and incorporates feedback-driven corrections into the tools, preserving successful procedures when later attempts fail. An optional active stereo interface reconstructs local geometry from wrist-camera RGB views to support grasp selection and clearance checks under occlusion. On RoboDojo, Uni-MemRSI-Base achieves a mean score of 94.35 and a success rate of 93.15\%, averaged equally across four capabilities. Matched evaluations further show that task-level memory reduces runtime on repeated tasks while keeping the planner weights fixed.
\end{abstract}

\vfill

\newpage

\section{Introduction}
\label{sec:intro}

Robotic manipulation gives embodied agents a means to act on the
physical world through interactions with objects~\cite{xu2026embodied}.
Everyday activities such as sorting objects, folding clothes, and
placing items in containers require perception, motion, and
verification to work together over multiple
steps~\cite{hu2026genvla,hu2026anyslot,chen2026egoomniworld,tu2026angularfm}.
Because repeated executions share procedural structure while object
poses and workspace layouts vary, improving through experience
requires deciding what to retain and what to determine anew.

A \emph{robot-use agent} (RUA) interprets task instructions and visual
observations, invokes tools for perception and robot control, and
uses execution feedback to decide its next
action~\cite{guo2026fast,chu2026openrua}. In a coding-based RUA,
a vision-language model (VLM) can express manipulation procedures
as executable programs that call these tools. Code as Policies and
VoxPoser connect language instructions to perception and robot
control through generated
code~\cite{liang2022code,huang2023voxposer}. PyRUA-Lean brings code
generation into the control loop, enabling an agent to check motion
outcomes and retry operations within a single Python
cell~\cite{si2026pyrua}. PyRUA-REAL further shows how agents can
draw on past trials to refine executable skills and guide subsequent
exploration~\cite{wang2026pyruareal}.

In long-horizon manipulation, knowing how to perform an individual
operation leaves open when to invoke it and what to verify before
proceeding. Given a new sorting layout, a planner can reuse the
sequence of perception, manipulation, and verification steps, but
must recompute placement targets whenever a basket moves.
Even within a single episode, differences in object geometry and
kinematic constraints may require the same operation to be executed
with different parameters. The challenge is to preserve useful
execution dependencies and checks while adapting the concrete
actions to the current scene.

A RoboDojo sorting episode illustrates this distinction. The robot
could not reach a pose for placing a toy car because its placement
routine fixed the gripper pitch at \(90^\circ\). A pitch of
\(60^\circ\) worked for the car, but hardcoding this new value would
still assume that one angle suits every object. The planner made
pitch an argument of the routine and reused it for the remaining
six objects, retaining the check that the arm had reached the release
pose before opening the gripper.

Such corrections become particularly valuable when the robot
encounters the same task again. If the execution session is reset
after each episode, the planner must rediscover the previously
established subgoal ordering, execution constraints, and tool
interfaces. Simply replaying a successful program, however, can
introduce errors because its geometric parameters and intermediate
states may no longer apply to the current layout. Moreover, failed
attempts can reveal missing execution checks or invalid assumptions
that remain relevant even when the overall procedure is sound.
We therefore study how a robot can preserve and progressively
refine its execution experience while adapting to changing scene
conditions.

We introduce \emph{Uni-MemRSI}, a framework for recursive
self-improvement that organizes manipulation experience at two
complementary levels, within an episode and across episodes of
the same task. Within an episode, the RUA backbone lets a
vision-language model write and revise \emph{parameterized tools}
in a persistent Python session. Each tool retains its control logic
and execution checks while the planner binds its arguments to the
current scene using visual observations and robot state.
Execution feedback further allows the planner to revise tool
interfaces and incorporate corrections into subsequent invocations.

Across episodes, \emph{MemRSI} retains the latest successful
workflow as an ordered sequence of calls together with the tools
they invoke. The sequence shows how observations and execution
feedback from one step guide the next. MemRSI stores the latest
failure diagnosis separately, so a failed attempt can inform
subsequent checks without displacing a working procedure.
As the planner adapts the workflow to a new layout, it can
incorporate earlier corrections into the tools themselves.
In shirt folding, for example, a correction that once required a
second call became a conditional retry inside the tool.
If the motion solver rejects the initial pose before motion begins,
the tool raises the target slightly and retries. A successful
revision becomes the reference for the next episode, allowing the
procedure to evolve while the model weights remain fixed.

We evaluate Uni-MemRSI on RoboDojo across 34 manipulation tasks
spanning generalization, precision, long-horizon execution, and
memory. Under the standard evaluation protocol, Uni-MemRSI-Base
achieves a mean score of 94.35 and a success rate of 93.15\%
using only within-episode memory. We further investigate how
parameterized tool reuse affects execution efficiency and how
cross-episode memory enables the agent to refine previously
acquired procedures. Detailed analyses of execution traces and
remaining failure cases provide further insight into the
capabilities and limitations of robot-use agents.

Our work makes three main contributions.
\begin{itemize}
  \item \textbf{Parameterized skill representation.}
  We introduce a parameterized skill representation that separates
  reusable control logic and execution constraints from scene-dependent
  parameter binding, enabling robots to refine tool interfaces through
  execution feedback and reuse the resulting skills under varying
  geometric and kinematic conditions.

  \item \textbf{Cross-episode recursive self-improvement.}
  We propose MemRSI, a non-parametric recursive self-improvement
  framework that jointly retains successful execution workflows and
  parameterized manipulation tools. By maintaining failure diagnoses
  separately and incorporating verified revisions into subsequent
  executions, MemRSI enables continual procedural refinement with
  frozen model weights.

  \item \textbf{State-of-the-art performance and experimental analysis.}
  Across 1,700 episodes, Uni-MemRSI-Base achieves a mean score of
  \textbf{94.35} and a success rate of \textbf{93.15\%}, surpassing
  the highest score reported on the official RoboDojo Agent
  leaderboard~\cite{robodojo2026agent} by \textbf{8.48} points.
  Through controlled ablations and large-scale analysis of
  agent-generated tools and execution traces, we investigate
  how parameter binding, tool reuse, and cross-episode memory
  contribute to manipulation performance and execution efficiency.
  We further examine the role of active stereo in addressing
  geometric uncertainty and occlusion during manipulation.

\end{itemize}

\section{Related Work}
\label{sec:related}

\paragraph{Robot-use agents and execution harnesses.}
The execution harness determines what a robot-use agent (RUA) can observe, compute, and command~\citep{isola2026robotuseagents}. Early evaluations of GPT-6 Astra on RoboDojo studied how a general-purpose model uses such interfaces to manipulate objects~\citep{zhang2026unexpected}.
OpenRUA gives a coding agent access to a native ROS~2 workspace, while HexaShell exposes a common robot API across simulation and hardware~\citep{chu2026openrua,gao2026hexashell}.
PyRUA-Lean runs Python cells in a persistent session, where the agent composes robot primitives and checks their execution feedback~\citep{si2026pyrua}.
Uni-MemRSI uses the session to carry measurements and tool definitions across planner calls. A tool can check whether a motion reached its target before issuing the next command, while the planner can request a fresh view to verify the resulting scene.

\paragraph{Executable tools and scene grounding.}
Robot-use agents can specify motion targets or call reusable routines. SOLVE grounds ordered end-effector keyposes with sparse depth queries and passes them to a motion planner for interpolation~\citep{li2026solve}.
URAI separates motion-tool construction from execution, when the agent selects tool arguments from current observations~\citep{ge2026urai}.
Uni-MemRSI uses the same separation to reuse tools across placements. The planner computes approach and release poses from the current receptacle geometry, while the placement routine checks that the arm has reached the release pose before opening the gripper.

\paragraph{Cross-episode reuse and self-improvement.}
Experience from completed episodes can guide both repeated execution and revisions to shared tools. Agent as Policy reduces execution time across trials by reusing saved procedures and programs~\citep{jia2026agent}. PyRUA-REAL retains experience and executable skills from robot trials to guide further exploration and code refinement~\citep{wang2026pyruareal}.
Recursia revises shared tools, execution contracts, and verifiers to support new skill compositions~\citep{chen2026recursia}. R$^2$SI uses completed episodes to propose edits to shared instructions, Python tools, and execution settings, then evaluates candidate versions on development tasks~\citep{zhang2026r2si}.
For repeated instances of a task, Uni-MemRSI retains successful tool-call sequences that record the order of perception, motion, and verification, along with failure diagnoses that identify conditions to check on the next attempt.
For reuse across tasks, process memory records subgoal dependencies, execution constraints, and applicability conditions. A placement procedure can specify a receptacle role and require a reachable opening, so the planner can bind that role to a new object and compute the poses for the current scene.

\section{Uni-MemRSI}
\label{sec:method}

Uni-MemRSI organizes manipulation memory across three progressive scopes. Section~\ref{sec:backbone} introduces the RUA execution backbone and its within-episode memory, where parameterized tools are synthesized, bound, and revised inside a single session. Section~\ref{sec:memrsi} presents MemRSI, which consolidates verified execution workflows and reusable tools across episodes of the same task for non-parametric recursive self-improvement. 

\begin{figure*}[!htbp]
    \centering
    \captionsetup{skip=1pt}
    \includegraphics[width=\linewidth]{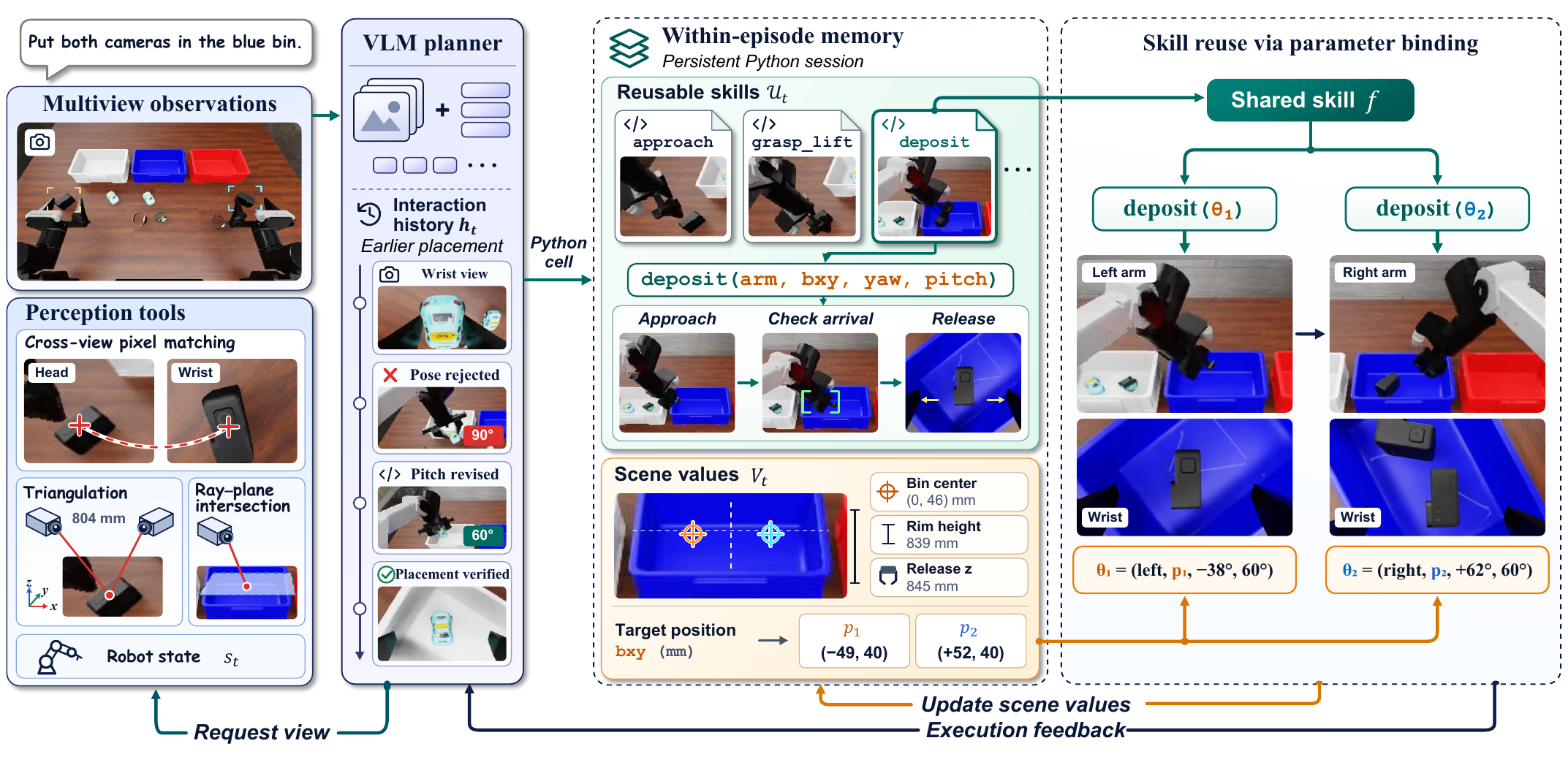}
    \caption{\textbf{Skill reuse through parameter binding in RUA.}
    A persistent Python session holds 3D targets from camera views
    and reusable tools. When the robot cannot reach a pose for
    placing a toy car, the planner makes gripper pitch adjustable.
    Later in the same RoboDojo episode, it reuses \texttt{deposit}
    to place two action cameras in the blue bin.
    The bindings \(\theta_1\) and \(\theta_2\) specify different
    arms, target positions, and yaw angles. Both calls verify
    arrival at the release pose before opening the gripper.}
    \label{fig:rua_pipeline}
\end{figure*}
\subsection{RUA Backbone Architecture}
\label{sec:backbone}

RUA serves as the execution backbone of Uni-MemRSI by coupling a vision-language model (VLM) planner with a multiview perception interface, a persistent Python session, and a robot executor. Given a task instruction, the planner decides which camera views to inspect and writes Python code for manipulation subgoals, while the session retains intermediate measurements and executable functions across turns. Because the executor returns motion and gripper feedback after every call, both the running program and the planner can adjust subsequent actions online. We instantiate the VLM planner with Astra.

\paragraph{Multiview perception and geometric grounding.}
Reliable manipulation requires metric 3D targets rather than 2D detections alone, so RUA pairs calibrated multiview cameras with geometric grounding routines. A head camera provides a workspace overview, whereas two wrist cameras capture closer views of the grippers and nearby objects. At planner decision \(t\), the visual observation combines the requested camera views \(\mathcal C_t\) as
\(o_t=\{(I_t^c,K^c,T_t^c)\}_{c\in\mathcal C_t}\),
where \(I_t^c\) is the RGB image of camera \(c\), \(K^c\) is its intrinsic matrix, and \(T_t^c\) maps camera coordinates to world coordinates. Alongside \(o_t\), the robot state \(s_t\) records joint angles, end-effector poses, tool center point positions, and normalized gripper openings.

To localize a 2D feature, the planner can pick image pixels directly, run custom image-processing code, or query a frozen SAM~3 model~\cite{carion2026sam3} with a text prompt; each detected instance returns a centroid, area, bounding box, and confidence score to narrow the search for a grasp point. Calibrated routines then back-project selected pixels into world rays and either triangulate a 3D point as the midpoint of the shortest segment between two rays or intersect a single ray with a known plane. Because the apparent center of a silhouette can shift across viewpoints, triangulation still requires identifying the same physical point in both views, and the routine rejects estimates with insufficient angular separation, nonpositive depth in either view, or excessive distance between the rays at closest approach.

\paragraph{Session state and parameterized tools.}
Across decisions within an episode, the planner tracks its interaction history \(h_t\) of prior requests, observations, and execution feedback, while the Python session maintains scene values \(V_t\) alongside user-defined functions \(\mathcal U_t\). These two parts of session state age differently: if a basket moves, its stored coordinates in \(V_t\) become stale, whereas a placement function in \(\mathcal U_t\) remains valid once given updated coordinates.

This separation motivates using \emph{parameterized tools} as the unit of skill reuse. Starting from a fixed set of primitives \(\mathcal F_0\) for arm motion, gripper control, returning home, and attempting explicitly specified alternative poses, the planner composes primitives and existing functions in \(\mathcal U_t\) into higher-level tools, such as extending a carry-to-opening routine with conditional release and withdrawal motions. Formally, a tool \(f\) specifies the control composition and execution guards, while an invocation \(f(\theta)\) binds that procedure to a concrete scene through \(\theta\), which encompasses both explicit arguments and scene values read from \(V_t\). In a placement tool, for instance, checking that the arm reached the release pose before opening the gripper belongs to \(f\), whereas the target pose belongs to \(\theta\); the planner can therefore redirect placement to a new target without rewriting the release conditions.

\paragraph{Closed-loop decisions and execution feedback.}
At decision \(t\), the planner conditions on the task instruction \(g\), visual observation \(o_t\), robot state \(s_t\), and interaction history \(h_t\) to generate its next request,
\begin{equation}
q_t \sim \pi_{\mathrm{VLM}}(\,\cdot\mid g,o_t,s_t,h_t\,).
\label{eq:planner_call}
\end{equation}
Each request \(q_t\) either asks for a new camera view, such as a wrist view, or submits a Python cell that defines and invokes manipulation tools; a single subgoal can span multiple turns.

Within the cell submitted at decision \(t\), let \(j\) index sequential manipulation calls, each of which may change the robot state or update the session before the next call runs. At call \((t,j)\), the program selects a tool \(f_{t,j}\in\mathcal F_0\cup\mathcal U_{t,j}\) from the fixed primitives and currently available functions, and computes its scene parameters from the latest available observation \(o_{t,j}\), robot state \(s_{t,j}\), and session values \(V_{t,j}\):
\begin{equation}
\theta_{t,j} = B_{t,j}(o_{t,j},s_{t,j},V_{t,j}).
\label{eq:parameter_binding}
\end{equation}
Here \(B_{t,j}\) denotes the online binding logic in the code generated for call \((t,j)\), such as choosing the arm holding an object and computing a release position from a stored basket center and a newly chosen offset. The robot executor \(\operatorname{Exec}\) then runs the selected tool with these parameters from state \(s_{t,j}\),
\begin{equation}
(a_{t,j}^{1:k},r_{t,j}) = \operatorname{Exec}(f_{t,j},\theta_{t,j},s_{t,j}),
\label{eq:tool_execution}
\end{equation}
where \(a_{t,j}^{1:k}\) is the ordered sequence of \(k\) low-level robot commands and \(r_{t,j}\) returns execution feedback such as target arrival status and remaining distance. If the executor rejects the target before motion begins, it reports the rejection in \(r_{t,j}\) with an empty command sequence (\(k=0\)).

This feedback supports closed-loop adaptation at two levels. Within the same cell, a tool can inspect \(r_{t,j}\) directly: a placement routine opens the gripper only if the arm reached the target without truncation, and after a partial motion it can read the updated pose to recompute the remaining displacement. By contrast, verifying whether a released object actually entered the receptacle can require requesting a new camera view on a subsequent turn.

\paragraph{Placement binding and online tool revision.}
To make Eq.~\eqref{eq:parameter_binding} concrete, consider one placement call and omit the indices \((t,j)\). Given a receptacle opening with horizontal center \((x_0,y_0)\) and rim height \(z_{\mathrm{rim}}\) in world coordinates, a horizontal offset \(u=(u_x,u_y)\) and a signed vertical offset \(\delta\) determine a 3D target \(p(\delta)\) used for both the approach and release waypoints in \(\theta\):
\begin{equation}
\begin{aligned}
p(\delta)&=(x_0+u_x, y_0+u_y, z_{\mathrm{rim}}+\delta),\\
\theta&=\bigl(\alpha, p(\delta_{\mathrm{app}}), p(\delta_{\mathrm{rel}}), R\bigr).
\end{aligned}
\label{eq:placement_binding}
\end{equation}
Here \(\alpha\) selects the left or right arm, \(R\) specifies the gripper orientation, and \(\delta_{\mathrm{app}}\) and \(\delta_{\mathrm{rel}}\) set the approach and release heights relative to the rim; for example, \(\delta_{\mathrm{app}}=0.07\,\mathrm{m}\) and \(\delta_{\mathrm{rel}}=0\) direct the arm to approach \(7\,\mathrm{cm}\) above the rim and release at rim height.

When execution feedback exposes a hardcoded assumption that prevents a tool from succeeding, the planner can revise the tool interface in \(\mathcal U_t\) once and handle subsequent variations through parameter binding. In one sorting episode, the initial placement routine fixed the gripper pitch at \(90^\circ\), and the motion solver rejected the first approach pose as unreachable. The planner exposed pitch as a tool argument, placed the first object at \(60^\circ\), and reused the revised tool across the remaining six objects by varying the arm, offset, height, or orientation through parameter binding.

\paragraph{From within-episode reuse to cross-episode memory.}
Because RUA expresses manipulation code as parameterized tools \(f(\theta)\) separated from online binding \(B_{t,j}\), verified routines already generalize across objects and poses within a single episode. In standalone RUA, however, the Python session resets once an episode ends, discarding both the task execution flow that succeeded and every refined tool in \(\mathcal U_t\). Even when solving a new instance of the same task under a randomized layout, the planner starts from an empty session and must rediscover subgoal ordering, kinematic constraints, and execution guards from scratch. At the same time, raw episode scripts cannot be replayed verbatim across episodes because \(B_{t,j}\) in Eq.~\eqref{eq:parameter_binding} may read transient session variables in \(V_{t,j}\) that become invalid once the scene changes. Section~\ref{sec:memrsi} addresses this gap by consolidating both episode-level workflows and parameter-bound tools into persistent task memory.
\begin{figure*}[!htbp]
    \centering
    \captionsetup{skip=2pt}
    \includegraphics[width=\linewidth]{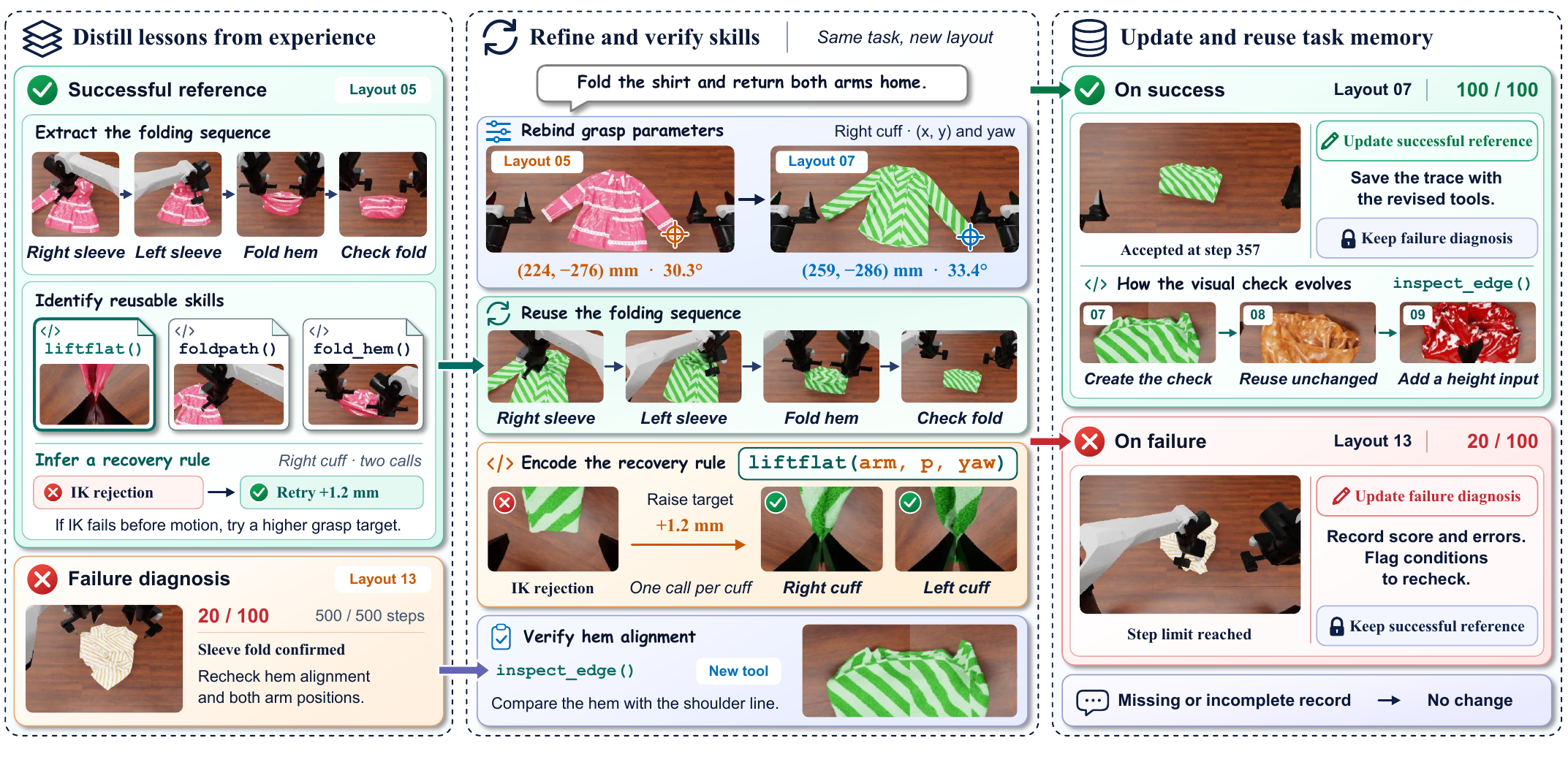}
    \caption{\textbf{Cross-episode recursive self-improvement in MemRSI.}
    In RoboDojo's shirt-folding task, the planner reuses the folding
    sequence from layout~05 and recomputes the grasp position and yaw
    for each cuff in layout~07.
    A correction that previously required a second call now runs
    inside \texttt{liftflat}. If inverse kinematics rejects the initial
    target before motion begins, the tool retries
    \(1.2\,\mathrm{mm}\) higher.
    Success updates only the successful reference, while a confirmed
    failure updates only the failure diagnosis.
    Later episodes reuse and refine the saved tools with the VLM
    weights fixed.}
    \label{fig:memrsi_pipeline}
\end{figure*}
\subsection{MemRSI: Cross-Episode Recursive Self-Improvement}
\label{sec:memrsi}

Even within the same task, consecutive episodes present randomized object poses, shifted receptacles, and new kinematic constraints. Replaying recorded trajectories or hardcoded scripts can fail when the layout changes, while a natural-language summary may omit the geometric rules and execution checks needed to adapt a procedure. MemRSI addresses this problem through non-parametric recursive self-improvement. It carries task-level memory into subsequent episodes of the same task without updating model weights. Successful experience captures two coupled levels of procedural knowledge: the \emph{episode-level execution workflow} and the \emph{parameterized manipulation tools} invoked at each stage. Failure diagnoses complement this experience by identifying which task conditions warrant further checks.

\paragraph{Why parameter binding enables tool reuse.}

RUA separates the control logic of a manipulation routine from
its scene-dependent parameters. This separation allows MemRSI
to reuse tools across episodes even when object configurations
and workspace layouts change. Given a previously successful
execution, the planner retrieves the corresponding tools and
preserves their applicable control logic and execution checks,
while recomputing their parameters from current observations
and robot states according to Eq.~\eqref{eq:parameter_binding}.
For example, a placement routine retains the requirement that
the arm reach the target before releasing an object, while its
approach and release poses are recomputed from the current
receptacle geometry. When a new layout changes how these poses
should be determined, the planner can further revise the
binding logic or the tool itself using execution feedback.

\paragraph{Task workflow and parameterized tools.}

When the task succeeds, MemRSI retains the ordered tool calls from episode \(e\) as its reference for subsequent episodes. Let \(\mathcal C_e=(c_{e,1},\ldots,c_{e,n_e})\), with \(c_{e,i}\) the \(i\)-th recorded Python call. The sequence links the task workflow to its tools.

\emph{Episode-level execution workflow.} Reliable tools alone do not specify how an entire episode should be orchestrated. The successful sequence shows how tool calls were ordered, which perception and geometric grounding steps preceded manipulation, and where execution feedback or visual checks governed the next step. The planner can use these dependencies to organize a new instance of the task.

\emph{Parameterized manipulation tools.} The successful sequence retains the tool definitions and invocations used in the episode. On retrieval, the planner can preserve applicable control logic and execution checks while rebinding parameters such as arm selection, target pose, and gripper opening. If a historical step produced an error or no longer fits the scene, the planner checks its downstream dependencies before repairing, omitting, or replanning that step.

\paragraph{Failure diagnosis and memory update.}

When the task fails, MemRSI updates a separate task diagnosis and preserves the latest successful sequence. If the final score matches a tier in the task rubric, the diagnosis identifies the condition credited at that tier and, where available, the condition for the next tier. Recent tool errors, exhaustion of the step budget, and instances where the planner declares success but the task remains incomplete provide additional evidence. In the next episode, the planner uses fresh observations to check any identified gap and verifies all completion conditions before declaring success. When the evidence does not identify a failed condition or its cause, the diagnosis leaves it unresolved.

\paragraph{Cross-episode rebinding and recursive refinement.}

At the start of episode \(e+1\), MemRSI retrieves the available records for the current task. Let \(\mathcal M_{\mathrm{task}}^{(e)}=(\mathcal S^{(e)},\mathcal D^{(e)})\) denote the task memory. Its two records are the latest successful reference \(\mathcal S^{(e)}\) and the latest failure diagnosis \(\mathcal D^{(e)}\). Adding this memory to Eq.~\eqref{eq:planner_call} gives
\begin{equation}
q_t^{(e+1)} \sim \pi_{\mathrm{VLM}}\bigl(\cdot\mid
  g^{(e+1)}, o_t^{(e+1)}, s_t^{(e+1)}, h_t^{(e+1)},
  \mathcal M_{\mathrm{task}}^{(e)}\bigr).
\label{eq:memrsi_planner}
\end{equation}
The observation, robot state, and interaction history in this expression belong to the current episode. A successful sequence provides a workflow and tool reference, and a failure diagnosis directs attention to steps or completion conditions that may need revision. The planner can use both records together. If only a failure diagnosis is available, it constructs a new procedure from the current instruction and observations and uses the diagnosis to guide its checks. If neither record is available, it plans from the current instruction and observations alone.

The planner executes the adapted procedure using current feedback, revising individual stages if the new layout exposes a geometric or kinematic constraint. The outcome of the task determines which record to update. Let \(y_e\) denote the outcome of episode \(e\) and \(\mathcal A_e\) its failure diagnosis, when available. The update is
\begin{equation}
\mathcal M_{\mathrm{task}}^{(e)} =
\begin{cases}
\bigl((g^{(e)},\mathcal C_e),\mathcal D^{(e-1)}\bigr),
    & y_e=\mathrm{success},\\
\bigl(\mathcal S^{(e-1)},\mathcal A_e\bigr),
    & y_e=\mathrm{failure},\\
\mathcal M_{\mathrm{task}}^{(e-1)},
    & \text{otherwise}.
\end{cases}
\label{eq:memrsi_update}
\end{equation}
The success and failure branches require a recorded execution sequence and a completed diagnosis, respectively. If the corresponding record is unavailable or the outcome is inconclusive, memory stays as it was. Both records are empty before the first episode of a task.

\section{Experiments}
\label{sec:exp}

We evaluate RoboDojo performance (Section~\ref{sec:exp_main}) and the contribution of task-level memory (Section~\ref{sec:exp_ablation}). We then examine how RUA reuses tools across repeated operations (Section~\ref{sec:exp_analysis}) and how active stereo helps bind those tools to a scene when obstacles or occlusion complicate a motion (Section~\ref{sec:active_stereo}).

\subsection{Experimental Setup}
\label{sec:exp_setup}

All experiments are conducted on a server equipped with eight NVIDIA A100 GPUs. The high-level agent interacts with the Astra 6.3 model through the Code CLI interface, while local computing resources support the execution and evaluation pipeline.

We evaluate our framework under two settings to separately examine within-task memory reuse and cross-task experience transfer.

\textbf{(1) Official-protocol evaluation with intra-task memory.}
The first setting strictly follows the official RoboDojo evaluation requirements. The agent is allowed to accumulate and reuse memory within the current task, enabling previously established tools and their scene-dependent parameters to be reused throughout execution. However, memory is isolated across different tasks: no cross-task experience transfer or iterative improvement is performed. This setting evaluates the agent's ability to organize and reuse execution experience within an individual task, highlighting the benefits of reusable tools and contextual parameter binding without relying on cross-task knowledge transfer.

\textbf{(2) Extended evaluation with cross-task iteration and active stereo vision.}
The second setting extends the first by enabling experience accumulation and iterative improvement across tasks, allowing previously acquired knowledge to benefit subsequent tasks. We further incorporate active stereo vision, enabling the agent to actively acquire multi-view observations for more informed scene understanding and geometric reasoning. Importantly, the agent does not access simulator-specific internal parameters, privileged environment states, or hidden ground-truth information. All perception and decision-making rely on information acquired through the available observation and interaction interfaces. This setting evaluates the additional benefits of cross-task experience transfer and active perception beyond within-task memory reuse.

\subsection{Main Quantitative Results}
\label{sec:exp_main}
\begin{table*}[!htbp]
\centering
\caption{\textbf{RoboDojo Agent results by capability.}
Baseline scores (0--100) and success rates (SR, \%) come from the RoboDojo leaderboard~\cite{robodojo2026agent}.
We sort each group by the mean score across four equally weighted dimensions. Bold marks the best value per column in each group.}
\label{tab:main_results}
\definecolor{rdBlue}{HTML}{1B527D}
\definecolor{rdBar}{HTML}{EDF3F9}
\definecolor{rdOurs}{HTML}{E4F4F1}
\small
\renewcommand{\arraystretch}{1.16}
\setlength{\tabcolsep}{3.4pt}
\newcommand{\rdhead}[1]{\multicolumn{2}{c}{\textbf{#1}}}
\newcommand{\rdsection}[1]{\rowcolor{rdBar}\multicolumn{12}{@{}l@{}}{\hspace{4pt}\color{rdBlue}\sffamily\bfseries #1}\tabularnewline}
\resizebox{\linewidth}{!}{%
\begin{tabular}{@{}ll*{5}{rr}@{}}
\toprule
 & & \rdhead{Dim. avg.} & \rdhead{Generalization} & \rdhead{Precision} & \rdhead{Long-Horizon} & \rdhead{Memory} \\
\cmidrule(lr){3-4}\cmidrule(lr){5-6}\cmidrule(lr){7-8}\cmidrule(lr){9-10}\cmidrule(l){11-12}
\textbf{Method} & \textbf{Agent} & Score & SR (\%) & Score & SR (\%) & Score & SR (\%) & Score & SR (\%) & Score & SR (\%) \\
\midrule
\rdsection{RoboDojo-Agent\enspace\textperiodcentered\enspace Standard Rules}
GPT-5.5~\cite{zhang2026unexpected} & GPT-5.5 & 0.70 & 0.42 & 0.20 & 0.00 & 0.42 & 0.00 & 0.51 & 0.00 & 1.67 & 1.67 \\
DeepSeek V4.1 Flash~\cite{zhang2026unexpected} & DeepSeek V4.1 Flash & 2.12 & 0.84 & 2.42 & 1.67 & 1.75 & 0.00 & 2.12 & 0.00 & 2.17 & 1.67 \\
GPT-6 Astra~\cite{zhang2026unexpected} & GPT-6 Astra & 27.63 & 20.36 & 33.36 & 30.50 & 12.65 & 4.00 & 21.45 & 8.25 & 43.04 & 38.67 \\
SOLVE-Base~\cite{robodojo2026solvebase} & GPT-6.2 Astra & 74.78 & 69.52 & 68.86 & 63.67 & 64.67 & 59.00 & 72.58 & 62.75 & 93.00 & 92.67 \\
HERON-WorldRUA~\cite{robodojo2026heron} & GPT-6.2 Astra & 85.87 & 82.81 & 77.05 & 73.50 & 81.23 & 79.25 & 87.20 & 80.50 & 98.00 & 98.00 \\
\rowcolor{rdOurs}
\textbf{Uni-MemRSI-Base} \textit{(ours)} & GPT-6.3 Astra & \textbf{94.35} & \textbf{93.15} & \textbf{91.06} & \textbf{89.17} & \textbf{94.49} & \textbf{94.00} & \textbf{93.19} & \textbf{90.75} & \textbf{98.67} & \textbf{98.67} \\
\midrule
\rdsection{RoboDojo-Agent\textsuperscript{*}\enspace\textperiodcentered\enspace Rule Differences\enspace\textperiodcentered\enspace Unranked}
GO-3 Nano Preview\textsuperscript{*}~\cite{agibot2026recursive} & Qwen 3.5-2B & 61.95 & 56.71 & 36.45 & 33.67 & 78.65 & 76.00 & 68.21 & 53.50 & 64.50 & 63.67 \\
Agent-as-Policy\textsuperscript{*}~\cite{jia2026agent} & GPT-6 Astra & 63.46 & 54.42 & 60.63 & 56.17 & 51.92 & 44.75 & 52.56 & 31.75 & 88.75 & 85.00 \\
Q0-Preview\textsuperscript{*}~\cite{qoo2026q0} & Claude Opus 5.5 & 73.20 & 67.34 & 64.00 & 58.67 & 65.30 & 58.50 & 69.80 & 58.50 & 93.68 & 93.67 \\
RPent-HarnessVLA\textsuperscript{*}~\cite{zhang2026harnessvla} & GPT-6.2 Astra & 76.85 & 71.81 & 73.23 & 68.50 & 77.89 & 74.25 & 76.69 & 65.50 & 79.60 & 79.00 \\
ME\_Brain\_RSI\textsuperscript{*}~\cite{mebrain2026rsi} & GPT-6 Astra & 76.89 & 68.33 & 62.75 & 55.83 & 83.69 & 79.75 & 75.49 & 54.75 & 85.62 & 83.00 \\
SOLVE\textsuperscript{*}~\cite{li2026solve} & GPT-6 Astra & 79.50 & 74.96 & 66.92 & 63.02 & 83.59 & 81.50 & 72.65 & 61.00 & 94.83 & 94.33 \\
BennuFork\textsuperscript{*}~\cite{sun2026bennuforkscalingagentforks} & MiMo-V2.6-Pro & 80.09 & 73.38 & 70.77 & 65.00 & 90.62 & 89.00 & 73.41 & 56.50 & 85.55 & 83.00 \\
PyRUA-REAL\textsuperscript{*}~\cite{wang2026pyruareal} & GPT-6 Astra & 81.42 & 76.75 & 60.65 & 55.33 & 93.04 & 92.00 & 84.62 & 73.00 & 87.35 & 86.67 \\
Mibot-RUA\textsuperscript{*}~\cite{xiaomi2026mibotrua} & GPT-6 Astra & 83.95 & 79.33 & 75.07 & 69.84 & 76.39 & 73.50 & 87.09 & 77.00 & 97.23 & 97.00 \\
HyperBrain-RSI\textsuperscript{*}~\cite{robodojo2026hyperbrain} & GPT-6.2 Astra & 89.70 & 86.13 & 84.83 & 79.50 & 85.24 & 84.25 & 90.56 & 82.75 & 98.17 & 98.00 \\
HexaShell\textsuperscript{*}~\cite{gao2026hexashell} & GPT-6.2 Astra & 89.80 & 87.52 & 83.72 & 80.00 & 86.44 & 84.00 & 89.71 & 86.75 & \textbf{99.33} & \textbf{99.33} \\
\rowcolor{rdOurs}
\textbf{Uni-MemRSI}\textsuperscript{*} \textit{(ours)} & GPT-6.3 Astra & \textbf{94.89}\textsuperscript{} & \textbf{93.79} & \textbf{91.73}\textsuperscript{} & \textbf{90.00} & \textbf{95.98} & \textbf{95.75} & \textbf{93.19} & \textbf{90.75} & 98.67 & 98.67 \\
\bottomrule
\end{tabular}%
}
\par\smallskip
\begin{minipage}{\linewidth}
\footnotesize
\raggedright
\textsuperscript{*} Evaluation rules differ.
\par

\end{minipage}
\end{table*}

\textbf{Comparison under standard rules.}
Table~\ref{tab:main_results} compares our local results with selected
RoboDojo Agent entries~\cite{robodojo2026agent}.
Early work evaluated general-purpose models directly as manipulation
policies~\cite{zhang2026unexpected}. Subsequent approaches differ in how
they specify and check robot motions. SOLVE~\cite{li2026solve} generates
a sparse sequence of end-effector keyposes for a motion planner to
interpolate. The WorldRUA design~\cite{ma2026heronworldruapreview}
models the robot, scene, and grasped object explicitly to check
trajectories before execution.
Uni-MemRSI-Base preserves execution checks when it reuses a tool.
For instance, the planner recomputes the release pose for each object,
while the placement tool always checks that the arm has reached that
pose before opening the gripper.

Across 34 tasks and 1,700 episodes, Uni-MemRSI-Base achieves a mean
score of \textbf{94.35} and a mean success rate of \textbf{93.15\%}.
It exceeds HERON-WorldRUA~\cite{robodojo2026heron}, the highest-scoring
standard baseline in the table, by \textbf{8.48} points and
\textbf{10.34} percentage points, respectively.
The corresponding margins over SOLVE-Base~\cite{robodojo2026solvebase}
are 19.57 points and 23.63 percentage points.
KnowinAgent-Uni Lite~\cite{robodojo2026agent} uses the same GPT-6.3 Astra
model as our system and has the highest success rate among the standard
baselines (83.69\%). Uni-MemRSI-Base exceeds it by 8.90 points in mean
score and 9.46 percentage points in success rate.

\textbf{Performance by capability.}
Generalization and Precision together account for 6.82 of the 8.48 points
separating Uni-MemRSI-Base from HERON-WorldRUA.
The respective score gaps are 14.01 and 13.26 points, and the success
rate gaps are 15.67 and 14.75 percentage points.
On Long-Horizon, the score gap is 5.99 points, while the success rate
rises from 80.50\% to 90.75\%.
Both systems score at least 98.00 on Memory, which tests whether the
agent can track states and recall earlier events within an
episode~\cite{robodojo2026simtasks}.
These comparisons evaluate complete systems. We examine the contributions
of tool reuse and memory separately in the experiments that follow.

\textbf{Remaining failures.}
Pooling episodes across tasks gives a success rate of 92.35\%
(1,570/1,700), compared with 93.15\% when capabilities receive equal weight.
Generalization shows the largest score gain over HERON-WorldRUA but
still accounts for half of the 130 failures.
Of these 65 failures, 46 occur on \emph{Store Laptop and Headphones}.
The robot often placed the laptop upright with the hinge facing down.
The placement tool can verify that the arm reached the release pose,
but verifying the final orientation also requires tracking the hinge.
Appendix~\ref{app:robodojo} examines these failures by task.

\textbf{Extended evaluation.}
With cross-task refinement and active stereo vision enabled together,
Uni-MemRSI\textsuperscript{*} achieves a mean score of \textbf{94.89}
and a mean success rate of \textbf{93.79\%}.
The reported averages exceed those of Base by 0.54 points and 0.64
percentage points. Precision shows the largest change, gaining 1.49
points in score and 1.75 percentage points in success rate.
Generalization gains 0.67 points and 0.83 percentage points,
while Long-Horizon and Memory remain unchanged.
Because both components change together, we cannot estimate their
individual contributions from this comparison.

For context, HexaShell\textsuperscript{*}~\cite{gao2026hexashell}
provides a shared Python interface for motion, perception, and robot state.
Its leaderboard results (89.80 and 87.52\%) are 5.09 points and
6.27 percentage points below our extended results, respectively.
We leave the starred entries unranked because their evaluation rules differ.
\subsection{Ablation Study}
\label{sec:exp_ablation}

\paragraph{Task-level RSI.}
We test whether task-level memory improves success on repeated RoboDojo tasks (Section~\ref{sec:memrsi}).
For each of five tasks, we compare 10 episodes with RSI disabled and 10 with RSI enabled, matching the layouts, seeds, planner, and execution budget across settings.
Both settings retain within-episode tool reuse. With RSI enabled, the planner can retrieve the latest successful tool-call sequence and the latest failure diagnosis for the task.

Task-level RSI improves success on three of the five tasks in Table~\ref{tab:task_rsi_ablation}, raising the pooled success rate from 40\% (20/50 episodes) to 66\% (33/50 episodes), a gain of 26 percentage points. Key insertion shows the largest gain (3/10 to 10/10), followed by \texttt{fold\_clothes} (4/10 to 9/10) and the standard laptop-and-headphones variant (3/10 to 4/10). Success counts remain unchanged for \texttt{hang\_mugs} (9/10) and the randomized laptop-and-headphones variant (1/10).

Mean paired runtime reductions range from 9.6\% to 38.7\%, with the largest reductions on \texttt{hang\_mugs} (38.7\%) and key insertion (36.0\%).

\begin{table}[!htbp]
\centering
\small
\caption{Per-task success counts and mean runtime reduction with task-level RSI. For each matched episode pair, the reduction is the time saved divided by the runtime without RSI, expressed as a percentage. We average these percentages over 10 pairs per task.}
\label{tab:task_rsi_ablation}
\begin{tabular}{@{}lccr@{}}
\toprule
\textbf{RoboDojo task} & \textbf{Without RSI} & \textbf{With RSI} & \textbf{Mean time reduction (\%)} \\
\midrule
fold\_clothes & 4/10 & 9/10 & 23.4 \\
hang\_mugs & 9/10 & 9/10 & 38.7 \\
insert key & 3/10 & 10/10 & 36.0 \\
store\_laptop\_and\_headphones & 3/10 &4/10 & 9.6 \\
store\_laptop\_and\_headphones\_random & 1/10 & 1/10 & 18.5 \\
\bottomrule
\end{tabular}
\end{table}

\subsection{Analysis of Parameter Binding, Tool Reuse, and Efficiency}
\label{sec:exp_analysis}

To verify the mechanisms behind Sections~\ref{sec:backbone} and~\ref{sec:memrsi}, we audit all 42,560 self-authored Python functions across all 1,700 RoboDojo episodes spanning 34 base tasks and 46 variants (48,915 Python cells), where each episode runs in an isolated session.

\paragraph{Manipulation tools and perception helpers are both parameter-bound, but binding governs manipulation reuse.}
We group user-defined functions by functional role into \emph{manipulation tools} that directly or transitively issue robot motion (12,493 tools: 2,790 direct and 9,703 composite) and \emph{perception and geometry helpers} for camera inspection, 3D grounding, and coordinate computation (25,338 helpers); the remaining 4,729 functions are lightweight gripper, homing, or robot-state wrappers. Under static AST dataflow analysis, a manipulation tool is \emph{parameter-bound} only when every motion target across every defined version derives from its formal parameters, while a perception or geometry helper is parameter-bound when formal parameters flow into its output or visual queries across every version. Both families are strongly parameterized (Figure~\ref{fig:binding_reuse}a): 90.4\% of manipulation tools (95.0\% direct, 89.0\% composite; 81.8\% of direct tools without intermediate locals) and 92.6\% of perception and geometry helpers are parameter-bound.

Separating the two families reveals why explicit binding matters most for actuation (Figure~\ref{fig:binding_reuse}b). Among perception and geometry helpers, even unbound zero-argument routines such as live camera or scene checks remain reusable across turns, so the reuse gap between bound and unbound helpers is only 1.3\(\times\) (75.3\% vs.\ 56.2\% on called helpers; 73.9\% overall). For manipulation tools, unbound code hardcodes scene poses into robot motion and rarely generalizes. Among reused manipulation tools, 98.1\% are parameter-bound (98.7\% direct, 97.7\% composite), and called bound tools are reused 5.4\(\times\) more often than unbound ones (61.4\% vs.\ 11.5\%, and 83.2\% vs.\ 21.5\% for direct tools). On \texttt{play\_stacking\_toy} (Figure~\ref{fig:reuse_cases}a), one unchanged \texttt{Seat} routine completes all ten placements and absorbs a 10.2\,mm grasp shift between consecutive stars solely by re-binding the hole-to-TCP offset \(\delta_i\) and layer index. Because RUA separates invariant control logic \(f\) from scene parameters \(\theta\), verified tools require minimal restructuring to enter cross-episode memory (Section~\ref{sec:memrsi}).

\begin{figure}[!htbp]
\centering
\includegraphics[width=\linewidth]{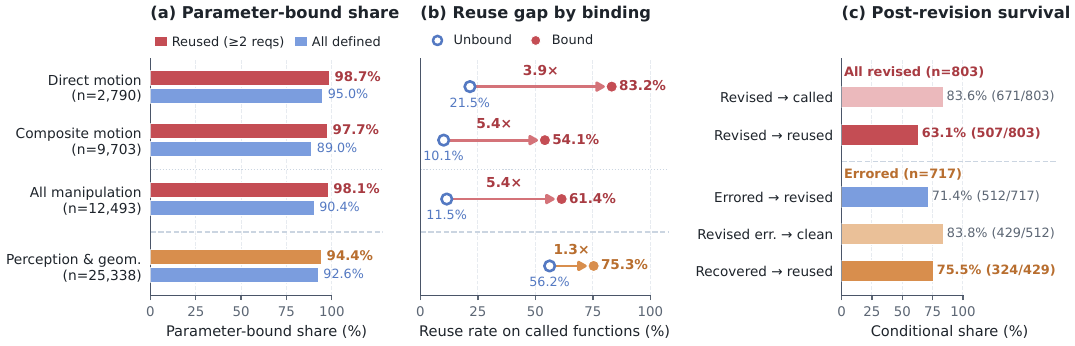}
\caption{\textbf{Parameter binding drives manipulation tool reuse, and reuse survives online revision.} Static all-sites dataflow audit over all 1,700 episodes (42,560 functions; 48,915 Python cells). \emph{(a)}~Parameter-bound share among all defined functions (blue) and reused functions invoked unchanged across \(\ge 2\) requests (crimson for manipulation tools; ochre for perception and geometry helpers). \emph{(b)}~Reuse rate on called functions comparing unbound (hollow blue) vs.\ parameter-bound routines, with ratio badges. \emph{(c)}~Post-revision survival across all revised functions (top) and errored functions (bottom).}
\label{fig:binding_reuse}
\end{figure}

\begin{figure}[!htbp]
\centering
\includegraphics[width=\linewidth]{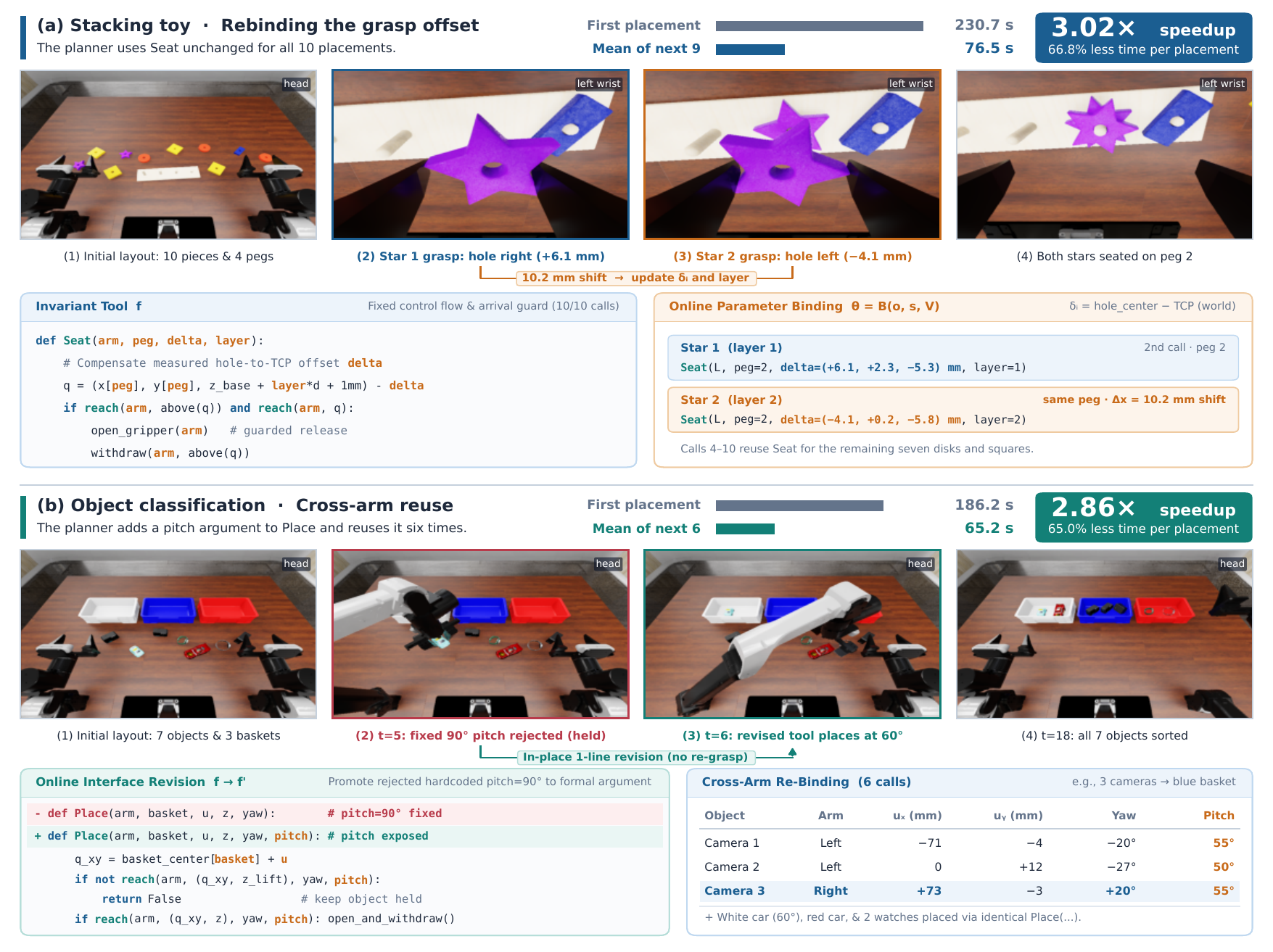}
\caption{\textbf{Within-episode tool reuse yields \(3.02\times\) speedup on stacking and \(2.86\times\) on sorting.} Speedup divides first-placement wall time (including planning and tool creation) by mean subsequent placement time in the same episode. \emph{(a)}~On \texttt{play\_stacking\_toy} (layout 48), unchanged \texttt{Seat} handles all ten placements, compensating for a 10.2\,mm grasp shift via \(\delta_i\) and layer index. \emph{(b)}~On \texttt{classify\_objects} (layout 22), exposing \texttt{pitch} after a \(90^\circ\) rejection completes the placement without re-grasping and reuses \texttt{Place} across six remaining objects and both arms.}
\label{fig:reuse_cases}
\end{figure}

\paragraph{Within-episode reuse is universal and survives failure-driven revision.}
Every episode (100\% of 1,700; median 23 functions per episode) reuses at least one unchanged function across distinct requests. Overall, 67.9\% of called functions, 73.9\% of called perception and geometry helpers, and 80.3\% of called direct motion tools are reused unchanged across requests. Reuse persists after online edits (Figure~\ref{fig:binding_reuse}c). Planners revise an existing function in place in 38.9\% of episodes (803 revised functions), invoke 83.6\% afterward, and reuse 63.1\% unchanged across two or more subsequent requests. Most online revisions occur in perception and geometry helpers (88.4\%, or 710 of 803; 63.9\% reused afterward), whereas parameterized manipulation tools rarely need structural edits because online refinement mainly improves grounding of \(\theta\) while control logic \(f\) stays stable. Among the 717 functions with an in-body exception, 71.4\% are revised in place, 83.8\% of those revisions run cleanly, and 75.5\% of the recovered functions are reused across at least two clean requests. On \texttt{classify\_objects} (Figure~\ref{fig:reuse_cases}b), exposing a rejected \(90^\circ\) \texttt{pitch} via a one-line edit lets the revised \texttt{Place} routine sort six remaining objects across both arms without re-grasping and lowers mean placement time from 186.2\,s to 65.2\,s (\(-65.0\%\)).

\paragraph{Reuse amortizes planning overhead while preserving execution fidelity.}
Across all 1,700 episodes, tool synthesis is sharply front-loaded and rapidly overtaken by reuse (Figure~\ref{fig:reuse_efficiency}a): newly defined functions peak at 4.49 per request on turn 2, prior-function reuse overtakes new synthesis by turn 4 (1.93 vs.\ 1.73), and by turn 15 reuse reaches 3.83 functions per request versus 0.64 new functions (a 6.0\(\times\) ratio and an 85.7\% drop from peak synthesis). To quantify how this shift translates into wall-clock efficiency, we segment verified reuse episodes across twelve manipulation tasks at the first completed operation and compare it with the mean of subsequent operations, excluding final homing (Figure~\ref{fig:reuse_efficiency}b--c). Across all twelve tasks, newly authored functions per operation fall by 83.3\%--98.1\% and planner requests drop by 25.3\%--89.3\%. On eleven of the twelve tasks, this lowers per-operation wall-clock time by 35.9\%--83.7\%.

\begin{figure}[!htbp]
\centering
\includegraphics[width=\linewidth]{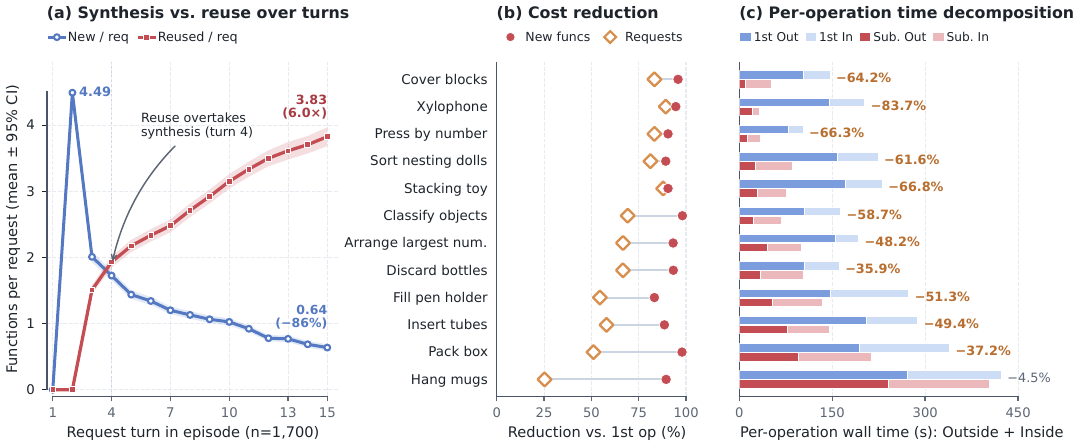}
\caption{\textbf{Tool reuse overtakes synthesis by turn 4 across all 1,700 episodes and cuts planning time by up to 90\%.} \emph{(a)}~Mean newly defined functions (blue) vs.\ reused prior functions (crimson) per request across all 1,700 episodes (shaded bands: 95\% CI). \emph{(b)}~Per-operation reduction in newly authored functions (crimson) and planner requests (ochre) across twelve verified reuse tasks. \emph{(c)}~Per-operation wall-clock time comparing the first operation (blue) against subsequent operations (crimson), split into outside-request planning (dark) and inside-request execution (light).}
\label{fig:reuse_efficiency}
\end{figure}

Decomposing wall-clock time into \emph{outside-request} overhead (VLM planning, synthesis, and scheduling) and \emph{inside-request} execution (tool calls, perception, and simulator RPC) pinpoints the speedup. Across those eleven tasks, outside-request time drops by 50.9\%--90.3\%, whereas physical execution changes little. On \texttt{cover\_blocks}, outside-request overhead plunges by 90.3\% (103.6\,s to 10.0\,s) while inside-request time shifts by only 0.6\% (42.7\,s vs.\ 42.4\,s). On \texttt{insert\_tubes}, outside-request time falls by 62.1\% versus 17.6\% for both inside-request execution and native simulation duration, and net per-item time still drops by 36.9\% with homing amortized. Even when later items require longer motion or handoffs (\texttt{arrange\_largest\_number}, \texttt{put\_bottles\_into\_dustbin}), planning reductions still yield 48.2\% and 35.9\% wall-clock savings. Only \texttt{hang\_mugs} shows a modest mean reduction (\(-4.5\%\)) despite an 89.5\% drop in new functions, because contact slips trigger physical re-grasps (648.5\,s vs.\ 342.6\,s per mug).

\subsection{Active Stereo for Manipulation under Occlusion}
\label{sec:active_stereo}

Reusing a motion still requires the planner to decide where the hand and its load can pass. A grasp centered on a headphone band can bring the finger roots into contact with a nearby laptop. As the wrist approaches, the hand can obscure the very gap the planner needs to measure. We equip RUA with an optional active stereo tool that reconstructs local surfaces from two wrist views and lets the planner check a candidate motion before execution.

We study six task variants that account for 78 of the 130 failures in the 1,700-episode evaluation (Appendix~\ref{app:failure_analysis}). With the evaluator held fixed, Astra~6.3 with active stereo solved \textbf{9 of 10} previously failed layouts at least once. Across those layouts, it succeeded in \textbf{17 of 27} attempts with a valid scan. We report these follow-up runs separately from the benchmark totals in Table~\ref{tab:main_results}.

\subsubsection{When to request a point cloud}
\label{sec:stereo_scans}

The planner uses ordinary triangulation when a visible landmark suffices. It requests an object scan to measure grasp geometry or a wider survey when the height of a rim or the space around the wrist could change the choice of motion. A scan updates the scene values \(V_t\) that bind the action parameters in Equation~\ref{eq:parameter_binding}. For instance, a transfer routine can set its transport height by adding a clearance margin to a measured rim height. The routine transfers across layouts while the point cloud stays local to the episode.

\begin{figure}[!ht]
\centering
\includegraphics[width=\linewidth]{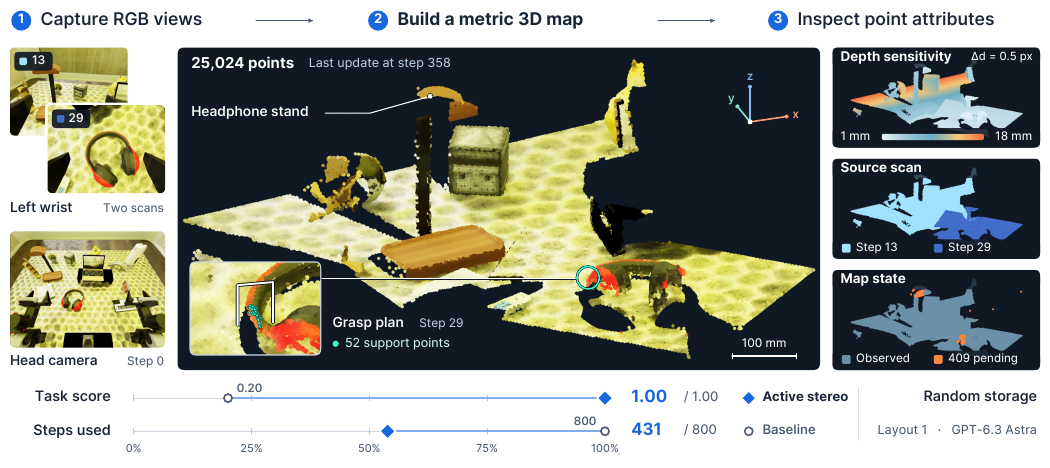}
\caption{\textbf{Measuring a pickup site and its destination.} On randomized storage layout~1, two wrist scans place the stand and headphones in a common frame. The inset shows 52 points between the proposed jaws. The right panels show depth sensitivity, scan origin and point status. The plot uses the native 0--1 score scale.}
\label{fig:storage_map}
\end{figure}

On randomized storage layout~1, the planner measures the headphone band and the stand in a common frame (Figure~\ref{fig:storage_map}). On the 100-point scale of Table~\ref{tab:cloud_scores}, the stereo run scored 100 in 431 steps and the reference run scored 20 in 800 steps. Figure~\ref{fig:storage_actions} shows how the agent moves both objects.

\begin{figure}[!ht]
\centering
\includegraphics[width=\linewidth]{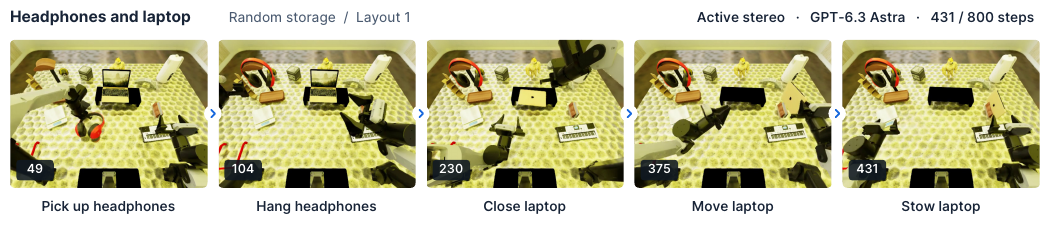}
\caption{\textbf{Checking the outcome after contact.} The agent hangs the headphones on the stand and stows the laptop in the rack on randomized storage layout~1. The sequence shows how the scene changes after the scans in Figure~\ref{fig:storage_map}.}
\label{fig:storage_actions}
\end{figure}

The map in Figure~\ref{fig:storage_map} retains part of the original headphone outline even after the headphones are on the stand (Figure~\ref{fig:storage_actions}). A surface that leaves the camera's field of view may still be useful. A surface moved by contact needs confirmation before the planner can grasp it again.

\subsubsection{From wrist images to action parameters}
\label{sec:stereo_geometry}

\paragraph{Acquire geometry on demand.}
The planner selects a stationary region and a free wrist. A single wrist camera captures two RGB views separated by a nominal lateral motion of 35\,mm. The motion consumes native steps. The planner can query a valid pair repeatedly without moving again. We rectify the images with the measured camera poses and reject baselines below 8\,mm. A frozen FoundationStereo Small model~\citep{wen2025foundationstereo} estimates forward and reverse disparities \(d_f,d_r\). For pixel \((u,v)\), rectified focal length \(f\) in pixels and measured baseline \(B\) in meters, the match, cycle error and depth are
\begin{equation}
 u'=u-d_f(u,v),\qquad e=\lvert u'+d_r(u',v)-u\rvert,\qquad Z=\frac{fB}{d_f(u,v)}.
 \label{eq:cloud_depth}
\end{equation}
We retain in-bounds matches with \(d_f\geq1\) pixel, \(d_r>0\), \(e\leq1.5\) pixels and finite positive depth. An object scan requires at least 12 matches inside both masks covering at least 25\% of the first mask. A region scan retains surrounding surfaces so that the planner can also check clearance.

\paragraph{Separate occlusion from motion.}
We transform the reconstructed points into world coordinates and keep one observation per 4\,mm voxel with its source scan. An occluded surface remains available when the wrist turns away. Contact can instead make a point's location uncertain. Such a point can still warn of an obstacle, but it cannot justify a new grasp. Where neither view establishes clearance, the planner can request a different viewpoint. Figure~\ref{fig:cloud_scene} illustrates the distinction. Turning the camera toward the egg holder hides the basket but leaves its location unchanged. Moving an egg invalidates the earlier estimate of that egg's position.

\begin{figure}[!ht]
\centering
\includegraphics[width=\linewidth]{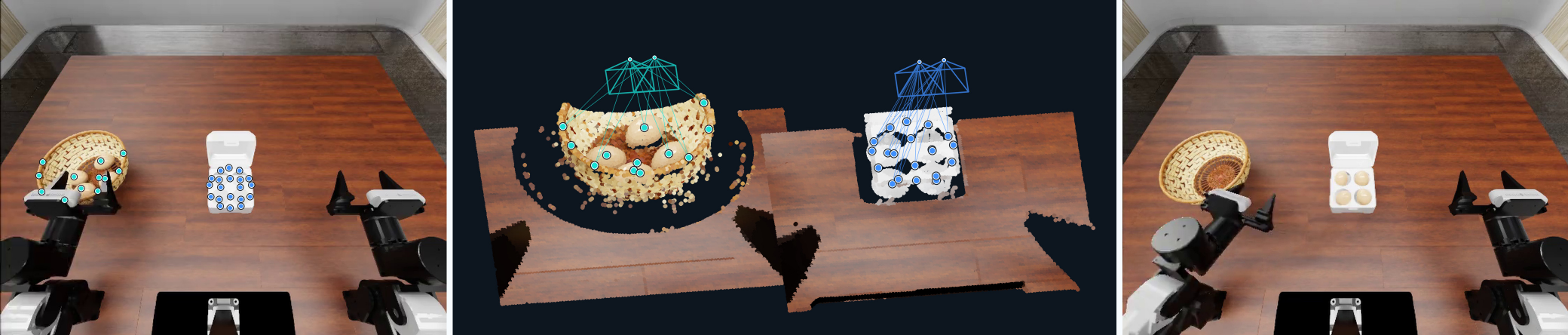}
\caption{\textbf{Retaining geometry across views.} A wrist view of the holder provides little evidence about the basket. The shared map preserves both sites, so the planner can query the pickup surface after inspecting the destination.}
\label{fig:cloud_scene}
\end{figure}

\paragraph{Check clearance for the hand and its load.}
The planner can preview a candidate without commanding the gripper. The selector checks reachability, evidence of the target between the jaws and clearance around the hand. A blocked approach can prompt a new pose or a new scan. During transfer, the object can extend beyond the hand. Given a measured object point \(p\) and gripper pose \((R_0,t_0)\) at grasp, the predicted position of that point at a candidate pose \((R,t)\) is
\begin{equation}
 \widehat p(R,t)=R R_0^\top(p-t_0)+t .
 \label{eq:cloud_offset}
\end{equation}
Under this rigid-grasp assumption, the planner can estimate clearance along the route and compensate for an off-center grasp at release. If the object slips, a free wrist can remeasure it. After release, a new observation can verify where it settled.

\subsubsection{How scene geometry guides grasping and transfer}
\label{sec:stereo_replay}

\paragraph{Rank grasps by hand clearance.}
In offline replay on standard storage layout~1, we modeled the wrist, crossbar and finger roots as boxes and compared two fixed grasps. Both wrist maps favored pose~1 when cropped to the headphones. Including the laptop edge reversed both rankings. On one map, the edge intersected the modeled finger root at pose~1, reducing its estimated clearance from \(+14.94\) to \(-3.32\)\,mm. The gap at pose~2 remained \(+10.03\)\,mm.

\paragraph{Preserve grasp evidence across views.}
When the wrist camera faces the egg holder, the basket can fall out of view (Figure~\ref{fig:cloud_scene}). On layout~28, a single basket scan supplied 87, 81, 89 and 92 supporting points for the four selected grasps. In replay, we fixed candidate poses, initial joint angles and obstacles. Restricting grasp evidence to the latest scan left no admissible candidate at any of the four decisions.

\paragraph{Plan for the carried object.}
A gripper can clear a rim while its load strikes it. For a rigid grasp, the planner can use Equation~\ref{eq:cloud_offset} to check the object's path and align it for release. After release, the gripper pose no longer locates the object. In Figure~\ref{fig:cloud_process}, the right hand sets a bottle down and the left wrist scans it again before the next grasp.

\paragraph{Clearance and physical disturbance.}
We compared two withdrawals from the same post-release state on packing layout~2. Raising the hand took three extra steps and increased estimated clearance from \(-13.74\) to \(+22.81\)\,mm. At the same simulation step, two flap corners had moved 50.71 and 45.48 pixels on the direct route but just 0.12 and 0.09 pixels on the raised route. In a separate test, the box tipped despite positive predicted clearance. A fresh observation can reveal disturbances that the map misses.

\begin{figure}[p]
\centering
\includegraphics[width=\linewidth,height=0.875\textheight,keepaspectratio]{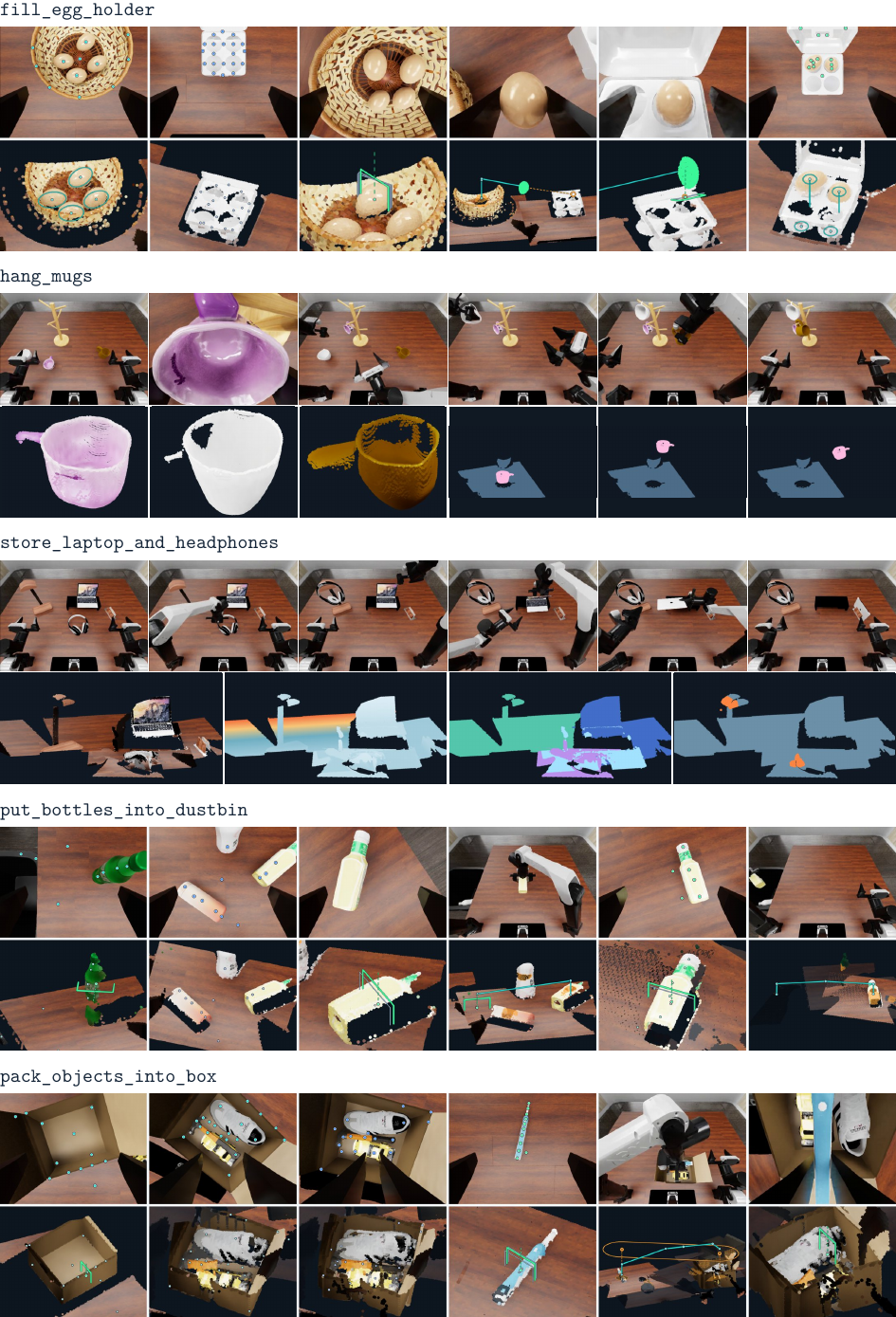}
\caption{\textbf{Active stereo across five manipulation tasks.} Each task pairs camera views (above) with geometric estimates (below). In the first task, green points in column four mark the egg's predicted position during transfer. Mug scans reveal the rim and handle. The storage map locates the headphones relative to the laptop edge. For the bottle, columns four and five show the intermediate placement and the next wrist scan. For packing, the planner remeasures the partly filled box before placing the toothbrush.}
\label{fig:cloud_process}
\end{figure}

\subsubsection{Layout scores and recovery across repeated attempts}
\label{sec:stereo_scores}

Table~\ref{tab:cloud_scores} measures the best outcome observed for each layout. We pool runs with a valid scan across stereo policy versions, retain the highest native score for each task--layout pair and weight each pair equally within a model. Across 15 layouts spanning six task variants, these scores averaged \textbf{96.00} for Astra~6.3, compared with a reference mean of 55.33 (\textbf{+40.67} points). Across four packing layouts, Astra~6.2 averaged \textbf{77.50} versus 42.50 (\textbf{+35.00} points).

\newcommand{\CloudMeasurements}{%
\CloudSeries{6.3}

\CloudTask{hang\_mugs}
\CloudLayout{7}{40}{100}
\CloudLayout{8}{100}{100}
\CloudLayout{}{}{}
\CloudLayout{}{}{}
\CloudLayout{}{}{}
\EndCloudTask

\CloudTask{fill\_egg\_holder}
\CloudLayout{1}{100}{100}
\CloudLayout{14}{40}{100}
\CloudLayout{28}{40}{100}
\CloudLayout{}{}{}
\CloudLayout{}{}{}
\EndCloudTask

\CloudTask{store\_laptop\_and\_headphones}
\CloudLayout{1}{20}{100}
\CloudLayout{2}{20}{100}
\CloudLayout{}{}{}
\CloudLayout{}{}{}
\CloudLayout{}{}{}
\EndCloudTask

\CloudTask{store\_laptop\_and\_headphones\_random}
\CloudLayout{1}{20}{100}
\CloudLayout{2}{20}{100}
\CloudLayout{}{}{}
\CloudLayout{}{}{}
\CloudLayout{}{}{}
\EndCloudTask

\CloudTask{put\_bottles\_into\_dustbin}
\CloudLayout{4}{40}{100}
\CloudLayout{5}{40}{40}
\CloudLayout{}{}{}
\CloudLayout{}{}{}
\CloudLayout{}{}{}
\EndCloudTask

\CloudTask{pack\_objects\_into\_box}
\CloudLayout{0}{50}{100}
\CloudLayout{1}{100}{100}
\CloudLayout{2}{100}{100}
\CloudLayout{3}{100}{100}
\CloudLayout{}{}{}
\EndCloudTask
\CloudMean

\CloudSeries{6.2}

\CloudTask{pack\_objects\_into\_box}
\CloudLayout{0}{10}{100}
\CloudLayout{1}{50}{100}
\CloudLayout{2}{100}{100}
\CloudLayout{3}{10}{10}
\CloudLayout{}{}{}
\EndCloudTask
\CloudMean
}

\begingroup
\ExplSyntaxOn
\tl_new:N \l_cloud_body_tl
\tl_new:N \l_cloud_task_tl
\seq_new:N \l_cloud_layouts_seq
\prop_new:N \l_cloud_baselines_prop
\prop_new:N \l_cloud_scores_prop
\fp_new:N \l_cloud_base_fp
\fp_new:N \l_cloud_stereo_fp
\int_new:N \l_cloud_ref_count_int
\int_new:N \l_cloud_all_int
\cs_new:Npn \cloud_decimal:n #1
  {
    \int_div_truncate:nn {#1}{100}.
    \int_compare:nNnT {\int_mod:nn{#1}{100}} < {10} {0}
    \int_mod:nn {#1}{100}
  }
\cs_new:Npn \cloud_score:n #1
  { \cloud_decimal:n { \fp_eval:n {round(abs(#1)*100,0)} } }
\cs_new:Npn \cloud_higher:nn #1#2
  {
    \fp_compare:nNnTF {#1} > {#2}
      { \exp_not:N \textbf { \cloud_score:n {#1} } }
      { \cloud_score:n {#1} }
  }
\cs_new:Npn \cloud_difference:n #1
  {
    \fp_compare:nNnT {round(#1,2)} > {0} { \exp_not:n {\(+\)} }
    \fp_compare:nNnT {round(#1,2)} < {0} { \exp_not:n {\(-\)} }
    \cloud_score:n {#1}
  }
\cs_new:Npn \cloud_cells:nn #1#2
  {
    & \cloud_higher:nn {#1}{#2}
    & \cloud_higher:nn {#2}{#1}
    & \cloud_difference:n {(#2)-(#1)}
    \exp_not:N \\
  }
\cs_new_protected:Npn \CloudSeries #1
  {
    \fp_zero:N \l_cloud_base_fp
    \fp_zero:N \l_cloud_stereo_fp
    \int_zero:N \l_cloud_ref_count_int
    \int_zero:N \l_cloud_all_int
    \tl_put_right:Nn \l_cloud_body_tl
      { \midrule \multicolumn{5}{l}{\textbf{Astra~#1}} \\ }
  }
\cs_new_protected:Npn \CloudTask #1
  {
    \tl_set:Nn \l_cloud_task_tl {\texttt{#1}}
    \seq_clear:N \l_cloud_layouts_seq
    \prop_clear:N \l_cloud_baselines_prop
    \prop_clear:N \l_cloud_scores_prop
  }
\cs_new_protected:Npn \cloud_validate:n #1
  {
    \regex_match:nnF {\A [0-9]+ (\.[0-9]+)? \Z} {#1}
      { \PackageError{Cloud}{Expected~a~numeric~score}{} }
    \fp_compare:nNnT {#1} > {100}
      { \PackageError{Cloud}{Score~outside~0--100}{} }
  }
\cs_new_protected:Npn \CloudLayout #1#2#3
  {
    \tl_if_blank:nF {#1#2#3}
      {
        \regex_match:nnF {\A (0|[1-9][0-9]*) \Z} {#1}
          { \PackageError{Cloud}{Invalid~layout~ID}{} }
        \seq_if_in:NnT \l_cloud_layouts_seq {#1}
          { \PackageError{Cloud}{Duplicate~layout~#1}{} }
        \tl_if_blank:nF {#2} { \cloud_validate:n {#2} }
        \cloud_validate:n {#3}
        \seq_put_right:Nn \l_cloud_layouts_seq {#1}
        \prop_put:Nnn \l_cloud_baselines_prop {#1}{#2}
        \prop_put:Nnn \l_cloud_scores_prop {#1}{#3}
      }
  }
\cs_new_protected:Npn \EndCloudTask
  {
    \seq_sort:Nn \l_cloud_layouts_seq
      { \int_compare:nNnTF {##1}>{##2} {\sort_return_swapped:}{\sort_return_same:} }
    \tl_put_right:Nn \l_cloud_body_tl {\midrule}
    \seq_map_inline:Nn \l_cloud_layouts_seq
      {
        \prop_get:NnN \l_cloud_baselines_prop {##1} \l_tmpa_tl
        \prop_get:NnN \l_cloud_scores_prop {##1} \l_tmpb_tl
        \fp_add:Nn \l_cloud_stereo_fp {\l_tmpb_tl}
        \int_incr:N \l_cloud_all_int
        \tl_put_right:Nx \l_cloud_body_tl
          { \exp_not:V \l_cloud_task_tl & ##1 }
        \tl_if_blank:VTF \l_tmpa_tl
          {
            \tl_put_right:Nx \l_cloud_body_tl
              { & -- & \cloud_score:n {\l_tmpb_tl} & -- \exp_not:N \\ }
          }
          {
            \fp_add:Nn \l_cloud_base_fp {\l_tmpa_tl}
            \int_incr:N \l_cloud_ref_count_int
            \tl_put_right:Nx \l_cloud_body_tl
              { \cloud_cells:nn {\l_tmpa_tl}{\l_tmpb_tl} }
          }
        \tl_clear:N \l_cloud_task_tl
      }
  }
\cs_new_protected:Npn \CloudMean
  {
    \int_compare:nNnT {\l_cloud_all_int} > {0}
      {
        \tl_put_right:Nn \l_cloud_body_tl {\midrule \textbf{Mean~score} & }
        \int_compare:nNnTF {\l_cloud_ref_count_int} = {\l_cloud_all_int}
          {
            \tl_put_right:Nx \l_cloud_body_tl
              {
                \cloud_cells:nn {\l_cloud_base_fp/\l_cloud_all_int}
                                {\l_cloud_stereo_fp/\l_cloud_all_int}
              }
          }
          {
            \tl_put_right:Nx \l_cloud_body_tl
              { & -- & \cloud_score:n {\l_cloud_stereo_fp/\l_cloud_all_int} & -- \exp_not:N \\ }
          }
      }
  }
\cs_new:Npn \CloudRows {\tl_use:N \l_cloud_body_tl}
\ExplSyntaxOff
\CloudMeasurements
\begin{table}[!ht]
\centering
\footnotesize
\setlength{\tabcolsep}{7pt}
\renewcommand{\arraystretch}{1.06}
\caption{\textbf{Reference and best active stereo scores by layout.} Each task and layout at seed~0 contributes once to the mean. The packing references for Astra~6.3 layout~2 and Astra~6.2 layout~3 come from the original Astra~6.2 evaluation. \(\Delta\) is the active stereo score minus the reference score.}
\label{tab:cloud_scores}
\resizebox{\linewidth}{!}{%
\begin{tabular*}{1.117\linewidth}{@{\extracolsep{\fill}\hspace{\tabcolsep}}lcrrr}
\toprule
Task & Layout & Reference \(\uparrow\) & Active stereo \(\uparrow\) & \(\Delta\) (pts) \\
\CloudRows
\bottomrule
\end{tabular*}%
}
\end{table}
\endgroup

\paragraph{Recovery and repeatability.}
For recovery, we restrict the comparison to reference failures with the same model and evaluator. Astra~6.3 completed 9/10 layouts at least once (90\%) and succeeded in 17/27 attempts with a valid scan (62.96\%, 1--6 attempts per layout). Astra~6.2 recovered both packing layouts and succeeded in 13/34 such attempts (38.24\%, 11--23 per layout). Including one Astra~6.2 run with two failed scans gives 13/35.

On all four laptop and headphone storage layouts, Astra~6.3 reached 100 against a reference score of 20. It succeeded in 4/4 runs of the randomized variant and 2/7 runs of the standard variant. A scan can locate the laptop hinge, but the planner still needs to know which edge belongs in the rack (Appendix~\ref{app:failure_analysis}).

\paragraph{Packing across four layouts.}
Astra~6.3 completed all four layouts with one frozen stereo policy. Layout~1 took 930 steps and six valid scans (42\,min~11\,s). Layout~2 took 656 steps and seven valid scans (36\,min~52\,s). Astra~6.2 scored 10 on layout~3 after 1,300 steps and four valid scans (39\,min~27\,s).

\paragraph{Matched configurations.}
We ran two configurations once each on six previously failed Astra~6.3 layouts. Stereo mapping with grasp and release selection succeeded on five. A version with added placement checks and transfer previews succeeded on three. Both failed on bottle disposal layout~5. One run left a bottle outside the bin. In the other, the gripper closed on empty space near the rim.
\section{Conclusion}
\label{sec:conclusion}

We introduced Uni-MemRSI to study which parts of a manipulation
episode a robot should carry forward to the next. Within an episode,
the planner reuses control logic and execution checks while computing
tool parameters from current observations. Across episodes of the
same task, it draws on the latest successful workflow and a separate
failure diagnosis to refine its tools. A correction that once required
a separate call can thus become a recovery rule that the tool invokes
only when the same condition arises again.

Under the standard RoboDojo rules, Uni-MemRSI-Base achieved a mean
score of 94.35 and a success rate of 93.15\%, averaged equally across
the four capabilities. In a separate matched ablation, adding task-level
memory reduced runtime on all five tasks, with mean reductions ranging
from 9.6\% to 38.7\%. For key insertion, the robot succeeded in all
10 trials with task-level memory, up from 3 of 10 without it.
Both settings allowed tool reuse within each episode. The results
therefore show that carrying experience across episodes can further
improve performance without updating the planner's weights.
\section*{Limitations}

Parameter rebinding adapts a stored procedure to a new layout when its control logic still applies. A change in grasp strategy, contact conditions, or subgoal order can require revising the procedure itself. Rebinding also depends on reliable geometric estimates from calibrated cameras and sufficient view coverage (Section~\ref{sec:backbone}). When an object moves without a fresh scan, the point cloud can retain outdated geometry. For example, the map still contained part of the headphones' original outline after they had been placed on the stand (Section~\ref{sec:stereo_scans}). Our controlled ablation evaluates reuse across layouts of the same RoboDojo task, so transfer of stored procedures between distinct tasks remains to be directly evaluated (Table~\ref{tab:task_rsi_ablation}).

\bibliography{biblio}

@inproceedings{liang2022code,
  author    = {Liang, Jacky and Huang, Wenlong and Xia, Fei and Xu, Peng and Hausman, Karol and Ichter, Brian and Florence, Pete and Zeng, Andy},
  title     = {Code as Policies: Language Model Programs for Embodied Control},
  booktitle = {2023 IEEE International Conference on Robotics and Automation (ICRA)},
  year      = {2023},
  pages     = {9493--9500},
  publisher = {IEEE},
  doi       = {10.1109/ICRA48891.2023.10160591},
  url       = {https://ieeexplore.ieee.org/document/10160591}
}

@inproceedings{huang2023voxposer,
  author    = {Huang, Wenlong and Wang, Chen and Zhang, Ruohan and Li, Yunzhu and Wu, Jiajun and Fei-Fei, Li},
  title     = {{VoxPoser}: Composable {3D} Value Maps for Robotic Manipulation with Language Models},
  booktitle = {Proceedings of the 7th Conference on Robot Learning},
  year      = {2023},
  editor    = {Tan, Jie and Toussaint, Marc and Darvish, Kourosh},
  pages     = {540--562},
  volume    = {229},
  series    = {Proceedings of Machine Learning Research},
  publisher = {PMLR},
  url       = {https://proceedings.mlr.press/v229/huang23b.html}
}

@article{si2026pyrua,
  author        = {Si, Ruiyang and Bi, Jianxin and Yang, Shunyu and Ni, Rui and Huang, Wenbo and Wang, Qiang and Jiang, Shulong and Zhang, Yintianrun and Ruan, Feixiang and Zhang, Kewei and Wang, Duomin and Li, Xiuyu and Feng, Haiwen and Dong, Zhen and Zhou, Daquan},
  title         = {Fewer Tokens, Better Action: {GPT-6 Astra} Robot Agents with 14\% Higher Success Rate but 65\% Fewer Tokens},
  journal       = {arXiv preprint arXiv:2610.01939},
  year          = {2026},
  eprint        = {2610.01939},
  archivePrefix = {arXiv},
  primaryClass  = {cs.CV},
  doi           = {10.48550/arXiv.2610.01939},
  url           = {https://arxiv.org/abs/2610.01939}
}

@article{wang2026pyruareal,
  author        = {Wang, Qiang and Bi, Jianxin and Jiang, Shulong and Si, Ruiyang and Huang, Wenbo and Chen, Kaiqi and Li, Jiaxin and Li, Liyun and Li, Xuanyi and Zhou, Daquan},
  title         = {{PyRUA-REAL}: Robot Exploration and Adaptive Learning through {RSI} in the Real World},
  journal       = {arXiv preprint arXiv:2611.06768},
  year          = {2026},
  eprint        = {2611.06768},
  archivePrefix = {arXiv},
  primaryClass  = {cs.RO},
  url           = {https://arxiv.org/abs/2611.06768}
}

@article{chen2026recursia,
  title={{Learning to Compose: Recursive Self-Improvement of Shared Executable Stacks for Zero-Shot Long-Horizon Robot Manipulation}},
  author={Yangzhi Chen and Feiran Liu and Zishuo Wang and Zijian Jin and Xin Zhu and Lecheng Ruan and Wenjuan Han},
  journal={arXiv preprint arXiv:2610.24464},
  year={2026},
  eprint={2610.24464},
  archivePrefix={arXiv},
  url={https://arxiv.org/abs/2610.24464v1}
}

@article{chu2026openrua,
  title={{OpenRUA: Robot-Use Agents Are Zero-Shot Visuomotor Policies}},
  author={Zhaoyang Chu and Earl T. Barr and Claire Le Goues and Peter O'Hearn and Mark Harman and Federica Sarro and He Ye},
  journal={arXiv preprint arXiv:2610.02459},
  year={2026},
  eprint={2610.02459},
  archivePrefix={arXiv},
  url={https://arxiv.org/abs/2610.02459v1}
}

@article{gao2026hexashell,
  title={{HexaShell: A Universal Harness for Robot Coding Agents in Simulation and the Real World}},
  author={Hongcheng Gao and Jianshu Zeng and Alex Zhou and Shijia Ge and Xuan Shangguan and Yazhe Wang and Yexing Wan and Zelin Zheng and Jay Zhu and Xiping Li and Di Wu and Yongli Wang and Lingyu He and Zhiqi Jia and Sihang Wu and Xiao He},
  journal={arXiv preprint arXiv:2610.23479},
  year={2026},
  eprint={2610.23479},
  archivePrefix={arXiv},
  url={https://arxiv.org/abs/2610.23479v3}
}

@article{ge2026urai,
  title={{Make Code as Policy Great Again: Frontier Agents Write, Call, and Evolve Robot Tools}},
  author={Shijia Ge and Alex Zhou and Jianshu Zeng and Yexing Wan and Di Wu and Zelin Zheng and Yazhe Wang and Zhiqi Jia and Xuan Shangguan and Jay Zhu and Yijun Liu and Lingyu He and Sihang Wu and Xiao He and Hongcheng Gao},
  journal={arXiv preprint arXiv:2609.39018},
  year={2026},
  eprint={2609.39018},
  archivePrefix={arXiv},
  url={https://arxiv.org/abs/2609.39018v1}
}

@misc{isola2026robotuseagents,
  title={{Robot-Use Agents}},
  author={Phillip Isola},
  year={2026},
  howpublished={Author essay},
  url={https://web.mit.edu/phillipi/www/writing/robot-use-agents.html}
}

@article{zhang2026r2si,
  title={{R$^2$SI: Recursive Robot Self-Improvement for Generalizable Embodied Agents}},
  author={Honglin Zhang and Xvyuan Liu and Zhaolu Wang and Wentao Jiang and Zhiheng Zheng and Yuwei Du and Chunjia Zhu and Zinuo Zhang and Changxi Wen and Shengyuan Wang and Xiaoqian Qi and Xin Jin and Zhaokun Yue and Haisheng Su and Wei Wu and Fengli Xu and Chen Gao and Yong Li},
  journal={arXiv preprint arXiv:2612.11024},
  year={2026},
  eprint={2612.11024},
  archivePrefix={arXiv},
  url={https://arxiv.org/abs/2612.11024v1}
}

@misc{robodojo2026agent,
  author        = {{RoboDojo Team}},
  title         = {{RoboDojo-Agent Leaderboard}},
  year          = {2026},
  howpublished  = {Simulation benchmark, four-capability average excluding Open},
  url           = {https://robodojo-benchmark.com/leaderboard?mountain=agent#agent}
}

@article{zhang2026unexpected,
  author        = {Zhang, Wenbo and Wang, Kaixuan and Ouyang, Yutao and Huang, Xiaoyu and Li, Liyang and Su, Kailun and Jin, Weiyang and Chai, Wenhao and Liang, Haotian and Dou, Zhiyang and Chen, Yue and Chen, Tianxing},
  title         = {{An Unexpected Robot Policy: Early Evaluations of GPT-6 Astra on RoboDojo and Beyond}},
  journal       = {arXiv preprint arXiv:2609.24170},
  year          = {2026},
  eprint        = {2609.24170},
  archivePrefix = {arXiv},
  url           = {https://arxiv.org/abs/2609.24170}
}

@misc{robodojo2026solvebase,
  author        = {{NVIDIA}},
  title         = {{SOLVE-Base}},
  howpublished  = {{RoboDojo} Agent Track evaluation record},
  year          = {2026},
  url           = {https://robodojo-benchmark.com/leaderboard/rollouts/SOLVE?bench=sim}
}

@misc{robodojo2026heron,
  author        = {{SCALABOT}},
  title         = {{HERON-WorldRUA}},
  howpublished  = {{RoboDojo} Agent Track evaluation record},
  year          = {2026},
  url           = {https://robodojo-benchmark.com/leaderboard/rollouts/InnerLoop?bench=sim}
}

@techreport{agibot2026recursive,
  author        = {{AgiBot Research Team}},
  title         = {{Appendix: Recursive Self-Improvement for Robotic Manipulation in RoboDojo}},
  institution   = {AgiBot},
  type          = {{GO-3 Nano Preview} technical appendix},
  year          = {2026},
  url           = {https://raw.githubusercontent.com/StevenWang30/XPolicyLab/e4178ee754413cd792d3a37e0411ea45c58761c3/policy/GO_3_Nano_preview/go3_agent_preview/docs/Appendix_Recursive_Self-Improvement_for_Robotic_Manipulation_in_RoboDojo.pdf}
}

@article{jia2026agent,
  author        = {Jia, Mengzhao and Lin, Yang and Zhang, Xixin and Zhang, Zhihan and Jiang, Meng},
  title         = {{Agent as Policy for Robotic Manipulation}},
  journal       = {arXiv preprint arXiv:2609.12541},
  year          = {2026},
  eprint        = {2609.12541},
  archivePrefix = {arXiv},
  url           = {https://arxiv.org/abs/2609.12541}
}

@misc{qoo2026q0,
  author        = {{Qoo Tech}},
  title         = {{Q0-Preview}},
  howpublished  = {{XPolicyLab} evaluation adapter for {RoboDojo}},
  year          = {2026},
  url           = {https://github.com/XPolicyLab/XPolicyLab/blob/main/policy/Q0_Preview/README.md}
}

@article{zhang2026harnessvla,
  author        = {Zhang, Yixian and Zhang, Huanming and Gao, Feng and Li, Xiao and Liu, Zhihao and Nie, Yi and Zhu, Chunyang and Qiu, Jiaxing and Yan, Yuchen and Liu, Jiyuan and Tang, Wenhao and Rao, Jiaji and Fang, Zhengru and Wei, Changxu and Wang, Yu and Ding, Wenbo and Yu, Chao},
  title         = {{Harness VLA: Steering Frozen VLAs into Reliable Manipulation Primitives via Memory-Guided Agents}},
  journal       = {arXiv preprint arXiv:2607.08448},
  year          = {2026},
  eprint        = {2607.08448},
  archivePrefix = {arXiv},
  url           = {https://arxiv.org/abs/2607.08448}
}

@misc{mebrain2026rsi,
  author        = {{ME Brain Team, Li Auto Inc.}},
  title         = {{ME\_Brain\_RSI}},
  howpublished  = {{XPolicyLab} evaluation adapter for {RoboDojo}},
  year          = {2026},
  url           = {https://github.com/Atom-zjx/XPolicyLab/blob/ME_Brain_RSI/policy/ME_Brain_RSI/README.md}
}

@article{li2026solve,
  author        = {Li, Xiang and Zhou, Hongyu and Li, Ya-Li and Li, Tao and Zhang, Rui and Lai, Junjie and Zhang, Weihua and Wang, Shengjin},
  title         = {{SOLVE: Sparse, Ordered Keyposes Make LLM Agents Versatile and Efficient Robot Manipulator}},
  journal       = {arXiv preprint arXiv:2611.34750},
  year          = {2026},
  eprint        = {2611.34750},
  archivePrefix = {arXiv},
  url           = {https://arxiv.org/abs/2611.34750}
}

@misc{xiaomi2026mibotrua,
  author        = {Fan, Yutao and Kang, Li and Ni, Zhenyang and Yu, Jiwen and Zhou, Heng and Qin, Yiran and Kong, Tao},
  title         = {{Xiaomi Mibot-RUA: A Harness for In-Loop Self-Improving Embodied Agents}},
  howpublished  = {Open-source software, Xiaomi Robotics},
  year          = {2026},
  url           = {https://github.com/ffanyt/Mibot-RUA-Preview}
}

@misc{robodojo2026hyperbrain,
  author        = {{Hyperplane Robotics}},
  title         = {{HyperBrain-RSI}},
  howpublished  = {{RoboDojo} Agent Track evaluation record},
  year          = {2026},
  url           = {https://robodojo-benchmark.com/leaderboard/rollouts/HyperBrain-RSI?bench=sim}
}

@inproceedings{wen2025foundationstereo,
  author    = {Wen, Bowen and Trepte, Matthew and Aribido, Joseph and Kautz, Jan and Gallo, Orazio and Birchfield, Stan},
  title     = {{FoundationStereo}: Zero-Shot Stereo Matching},
  booktitle = {Proceedings of the IEEE/CVF Conference on Computer Vision and Pattern Recognition},
  year      = {2025},
  url       = {https://openaccess.thecvf.com/content/CVPR2025/papers/Wen_FoundationStereo_Zero-Shot_Stereo_Matching_CVPR_2025_paper.pdf}
}

@misc{sun2026bennuforkscalingagentforks,
      title={BennuFork: Scaling Agent Forks at Development Time for LLM-Free Robot Policies}, 
      author={Zheng Sun and Ge Wang and Mingkai Jia and Ziyue Zhu and Rui Zhang and Qiang He and Zhiqi Xiao and Yi Zhong and Quanxing Pan and Ye Tian and Lin Shao},
      year={2026},
      eprint={2612.07080},
      archivePrefix={arXiv},
      primaryClass={cs.RO},
      url={https://arxiv.org/abs/2612.07080}, 
}

@article{ma2026heronworldruapreview,
  author  = {Ma, Baorui and Sun, Qihao and Yang, Jiahui and
             Wang, Zhiqiang and Jiang, Zheyuan and Yu, Chen},
  title   = {{HERON-WorldRUA-Preview}: Agentic Robots That
             Understand Their World Instead of Memorizing Tasks},
  journal = {arXiv preprint arXiv:2612.29099},
  year    = {2026},
  url     = {https://arxiv.org/abs/2612.29099}
}

@misc{robodojo2026simtasks,
  author       = {{RoboDojo Team}},
  title        = {{RoboDojo} Simulation Tasks},
  year         = {2026},
  howpublished = {RoboDojo Wiki},
  url          = {https://robodojo-benchmark.com/doc/sim-tasks/},
  note         = {Accessed December 21, 2026}
}

@article{xu2026embodied,
  title={Embodied AI for Scientific Discovery: From Physical Action to Scientific Evidence},
  author={Xu, Wenhao and Wang, Changwei and Chen, Shunpeng and Song, Yukun and Zhou, Sifan and Luo, Kaize and Xu, Shibiao and Zhao, Yuehua and Xu, Rongtao},
  journal={arXiv preprint arXiv:2611.04371},
  year={2026}
}

@article{chen2026egoomniworld,
  title={EgoOmniWorld: Unifying Egocentric Understanding via Ego-Action-World Interactions},
  author={Chen, Songruo and Fu, Yuqian and Li, Yu and Dong, Mingkang and Zhou, Sifan and Ren, Bin and Zheng, Xu and Qian, Tianwen and Elhoseiny, Mohamed and Fu, Yanwei},
  journal={arXiv preprint arXiv:2610.18499},
  year={2026}
}

@article{tu2026angularfm,
  title={AngularFM: Flow Matching on Joint Circles for Robot Manipulation},
  author={Tu, Jiahang and Wang, Yucheng and Chen, Yuzhuo and Li, Xiaohan and Wang, Xinyu and Ma, Yue and Mei, Liwen and Zhang, Wenhu and Yang, Fengyu and Zhou, Sifan and others},
  journal={arXiv preprint arXiv:2611.35721},
  year={2026}
}

@article{guo2026fast,
  title={Fast-RUA: Post-training a real-time robot-use agent},
  author={Guo, Yanjiang and Yan, Haodong and Zhong, Zhide and Ban, Tun and Ji, Xiang and Liu, Chenxin and Liu, Yichen and Lu, Qingzhou and Ma, Yibo and Shi, Chengming and others},
  journal={arXiv preprint arXiv:2612.06021},
  year={2026}
}

@article{hu2026genvla,
  title={GenVLA: Execution-Conditioned Parameter Generation for Vision-Language-Action Policies},
  author={Hu, Zhaofeng and Wang, Leyao and Wu, Minghui and Fu, Tianyu and Zhao, Chenxu and Zhang, Qinbo and Chen, Haoyu and Wang, Kai and Zhou, Sifan and Wang, Xiaobo and others},
  journal={arXiv preprint arXiv:2611.39395},
  year={2026}
}

@article{hu2026anyslot,
  title={AnySlot: Goal-Conditioned Vision-Language-Action Policies for Zero-Shot Slot-Level Placement},
  author={Hu, Zhaofeng and Zhou, Sifan and Zhang, Qinbo and Xu, Rongtao and Su, Qi and Mendez-Mendz, Jorge and Liang, Ci-Jyun},
  journal={arXiv preprint arXiv:2604.10432},
  year={2026}
}

@inproceedings{carion2026sam3,
  title     = {{SAM} 3: Segment Anything with Concepts},
  author    = {Carion, Nicolas and Gustafson, Laura and Hu, Yuan-Ting
               and Debnath, Shoubhik and Hu, Ronghang
               and Suris Coll-Vinent, Didac and Ryali, Chaitanya
               and Alwala, Kalyan Vasudev and Khedr, Haitham
               and Huang, Andrew and Lei, Jie and Ma, Tengyu
               and Guo, Baishan and Kalla, Arpit and Marks, Markus
               and Greer, Joseph and Wang, Meng and Sun, Peize
               and R{\"a}dle, Roman and Afouras, Triantafyllos
               and Mavroudi, Effrosyni and Xu, Katherine
               and Wu, Tsung-Han and Zhou, Yu and Momeni, Liliane
               and Hazra, Rishi and Ding, Shuangrui and Vaze, Sagar
               and Porcher, Francois and Li, Feng and Li, Siyuan
               and Kamath, Aishwarya and Cheng, Ho Kei
               and Doll{\'a}r, Piotr and Ravi, Nikhila
               and Saenko, Kate and Zhang, Pengchuan
               and Feichtenhofer, Christoph},
  booktitle = {The Fourteenth International Conference on Learning Representations},
  year      = {2026},
  url       = {https://openreview.net/forum?id=r35clVtGzw}
}
\bibliographystyle{colm2024_conference}

\clearpage

\section*{Appendix}
\appendix
\numberwithin{equation}{section}
\numberwithin{figure}{section}
\numberwithin{table}{section}
\section{Supplementary RoboDojo Results}
\label{sec:appendix}
\label{app:robodojo}

\subsection{Per-task results}
\label{app:per_task}

Table~\ref{tab:robodojo_per_task} reports results for 46 RoboDojo task variants. Each of the 34 base tasks contributes 50 episodes, split evenly between standard and randomized layouts for the 12 generalization tasks. The overall mean here weights episodes equally, whereas Table~\ref{tab:main_results} weights the four capabilities equally.

\begin{table}[!htbp]
\centering
\small
\urlstyle{tt}
\renewcommand{\arraystretch}{0.92}
\caption{\textbf{Per-task scores.} Counts in parentheses show successes out of total episodes for each variant. Mean scores include partial credit on a 0–100 scale.}
\label{tab:robodojo_per_task}
\begin{tabular*}{\linewidth}{@{\extracolsep{\fill}}lrr@{}}
\toprule
\textbf{Task} & \textbf{Success rate} & \textbf{Mean score} \\
\midrule
\multicolumn{3}{@{}l}{\textit{Generalization, standard}} \\
\nolinkurl{push_T} & 100\%\enspace\makebox[3.1em][r]{(25/25)} & 100.0 \\
\nolinkurl{store_laptop_and_headphones} & 12\%\enspace\makebox[3.1em][r]{(3/25)} & 27.2 \\
\nolinkurl{sort_nesting_dolls_by_size} & 100\%\enspace\makebox[3.1em][r]{(25/25)} & 100.0 \\
\nolinkurl{stack_bowls} & 100\%\enspace\makebox[3.1em][r]{(25/25)} & 100.0 \\
\nolinkurl{pack_objects_into_box} & 96\%\enspace\makebox[3.1em][r]{(24/25)} & 98.0 \\
\nolinkurl{hang_mugs} & 96\%\enspace\makebox[3.1em][r]{(24/25)} & 97.6 \\
\nolinkurl{arrange_largest_number} & 100\%\enspace\makebox[3.1em][r]{(25/25)} & 100.0 \\
\nolinkurl{make_toast} & 100\%\enspace\makebox[3.1em][r]{(25/25)} & 100.0 \\
\nolinkurl{fold_clothes} & 76\%\enspace\makebox[3.1em][r]{(19/25)} & 80.8 \\
\nolinkurl{stack_blocks} & 100\%\enspace\makebox[3.1em][r]{(25/25)} & 100.0 \\
\nolinkurl{pour_liquid_into_cup} & 100\%\enspace\makebox[3.1em][r]{(25/25)} & 100.0 \\
\nolinkurl{sweep_blocks} & 96\%\enspace\makebox[3.1em][r]{(24/25)} & 96.0 \\
\midrule
\multicolumn{3}{@{}l}{\textit{Generalization, random}} \\
\nolinkurl{stack_blocks_random} & 100\%\enspace\makebox[3.1em][r]{(25/25)} & 100.0 \\
\nolinkurl{sort_nesting_dolls_by_size_random} & 100\%\enspace\makebox[3.1em][r]{(25/25)} & 100.0 \\
\nolinkurl{stack_bowls_random} & 100\%\enspace\makebox[3.1em][r]{(25/25)} & 100.0 \\
\nolinkurl{arrange_largest_number_random} & 96\%\enspace\makebox[3.1em][r]{(24/25)} & 96.6 \\
\nolinkurl{pack_objects_into_box_random} & 88\%\enspace\makebox[3.1em][r]{(22/25)} & 88.4 \\
\nolinkurl{push_T_random} & 100\%\enspace\makebox[3.1em][r]{(25/25)} & 100.0 \\
\nolinkurl{store_laptop_and_headphones_random} & 4\%\enspace\makebox[3.1em][r]{(1/25)} & 21.6 \\
\nolinkurl{fold_clothes_random} & 80\%\enspace\makebox[3.1em][r]{(20/25)} & 83.2 \\
\nolinkurl{sweep_blocks_random} & 100\%\enspace\makebox[3.1em][r]{(25/25)} & 100.0 \\
\nolinkurl{make_toast_random} & 100\%\enspace\makebox[3.1em][r]{(25/25)} & 100.0 \\
\nolinkurl{hang_mugs_random} & 100\%\enspace\makebox[3.1em][r]{(25/25)} & 100.0 \\
\nolinkurl{pour_liquid_into_cup_random} & 96\%\enspace\makebox[3.1em][r]{(24/25)} & 96.0 \\
\midrule
\multicolumn{3}{@{}l}{\textit{Precision}} \\
\nolinkurl{pour_balls_into_vase} & 100\%\enspace\makebox[3.1em][r]{(50/50)} & 100.0 \\
\nolinkurl{play_Xylophone} & 74\%\enspace\makebox[3.1em][r]{(37/50)} & 74.0 \\
\nolinkurl{plug_in_charger} & 100\%\enspace\makebox[3.1em][r]{(50/50)} & 100.0 \\
\nolinkurl{insert_key} & 86\%\enspace\makebox[3.1em][r]{(43/50)} & 88.1 \\
\nolinkurl{deposit_coin} & 96\%\enspace\makebox[3.1em][r]{(48/50)} & 96.8 \\
\nolinkurl{fasten_screws} & 98\%\enspace\makebox[3.1em][r]{(49/50)} & 99.0 \\
\nolinkurl{build_tower} & 98\%\enspace\makebox[3.1em][r]{(49/50)} & 98.0 \\
\nolinkurl{insert_tubes} & 100\%\enspace\makebox[3.1em][r]{(50/50)} & 100.0 \\
\midrule
\multicolumn{3}{@{}l}{\textit{Long-horizon}} \\
\nolinkurl{fill_egg_holder} & 66\%\enspace\makebox[3.1em][r]{(33/50)} & 71.9 \\
\nolinkurl{classify_objects} & 100\%\enspace\makebox[3.1em][r]{(50/50)} & 100.0 \\
\nolinkurl{organize_table} & 96\%\enspace\makebox[3.1em][r]{(48/50)} & 99.0 \\
\nolinkurl{put_bottles_into_dustbin} & 74\%\enspace\makebox[3.1em][r]{(37/50)} & 83.8 \\
\nolinkurl{fill_pen_holder} & 98\%\enspace\makebox[3.1em][r]{(49/50)} & 98.8 \\
\nolinkurl{play_tic_tac_toe} & 100\%\enspace\makebox[3.1em][r]{(50/50)} & 100.0 \\
\nolinkurl{play_stacking_toy} & 100\%\enspace\makebox[3.1em][r]{(50/50)} & 100.0 \\
\nolinkurl{make_kong} & 92\%\enspace\makebox[3.1em][r]{(46/50)} & 92.0 \\
\midrule
\multicolumn{3}{@{}l}{\textit{Memory}} \\
\nolinkurl{press_by_number} & 92\%\enspace\makebox[3.1em][r]{(46/50)} & 92.0 \\
\nolinkurl{match_and_pick_from_conveyor} & 100\%\enspace\makebox[3.1em][r]{(50/50)} & 100.0 \\
\nolinkurl{swap_blocks} & 100\%\enspace\makebox[3.1em][r]{(50/50)} & 100.0 \\
\nolinkurl{imitate_sorting_sequence} & 100\%\enspace\makebox[3.1em][r]{(50/50)} & 100.0 \\
\nolinkurl{swap_T} & 100\%\enspace\makebox[3.1em][r]{(50/50)} & 100.0 \\
\nolinkurl{cover_blocks} & 100\%\enspace\makebox[3.1em][r]{(50/50)} & 100.0 \\
\midrule
\textbf{Average (episode-weighted)} &
\textbf{92.35\%}\enspace(1,570/1,700) &
\textbf{93.71} \\
\bottomrule
\end{tabular*}
\end{table}

\clearpage
\subsection{Failure analysis}
\label{app:failure_analysis}

The agent completed all 50 episodes on 16 of the 34 base tasks. Of the 130 failures across 1,700 episodes (7.65\%), \textbf{100 occurred on just five tasks (76.92\%)}. These five tasks had a combined failure rate of 40.00\% (100/250), compared with 2.07\% (30/1,450) for the other 29 tasks (Table~\ref{tab:robodojo_failures}).

\begin{table}[!htbp]
\centering
\small
\caption{\textbf{Where failures occur and how they end.} Rate uses the episodes in each row as its denominator. Share uses all 130 failures. The last two columns count overlapping subsets of failures. An episode can earn partial credit even when the planner declares success. The lower panel combines standard and randomized layouts.}
\label{tab:robodojo_failures}
\renewcommand{\arraystretch}{1.15}
\setlength{\tabcolsep}{3pt}
\begin{tabular*}{\linewidth}{@{\extracolsep{\fill}}lrrrrrr@{}}
\toprule
\textbf{Capability} & \textbf{Episodes} & \textbf{Failures} & \textbf{Rate (\%)} & \textbf{Share (\%)} & \textbf{Partial credit} & \textbf{Declared success} \\
\midrule
Generalization & 600 & 65 & 10.83 & 50.00 & 55 & 45 \\
Precision      & 400 & 24 & 6.00 & 18.46 & 10 & 15 \\
Long-horizon   & 400 & 37 & 9.25 & 28.46 & 26 & 11 \\
Memory         & 300 & 4  & 1.33 & 3.08 & 0 & 4 \\
\midrule
\textbf{Base task} & \textbf{Episodes} & \textbf{Failures} & \textbf{Rate (\%)} & \textbf{Share (\%)} & \textbf{Partial credit} & \textbf{Declared success} \\
\midrule
Store laptop and headphones & 50 & 46 & 92.00 & 35.38 & 41 & 41 \\
Fill egg holder             & 50 & 17 & 34.00 & 13.08 & 10 & 6 \\
Play xylophone              & 50 & 13 & 26.00 & 10.00 & 0 & 13 \\
Put bottles into dustbin    & 50 & 13 & 26.00 & 10.00 & 13 & 4 \\
Fold clothes                & 50 & 11 & 22.00 & 8.46 & 10 & 2 \\
Other 29 tasks              & 1,450 & 30 & 2.07 & 23.08 & 17 & 9 \\
\midrule
\textbf{Overall} & \textbf{1,700} & \textbf{130} & \textbf{7.65} & \textbf{100.00} & \textbf{91} & \textbf{75} \\
\bottomrule
\end{tabular*}
\end{table}

\paragraph{Why does an upright laptop fail?}
Storing the laptop and headphones accounts for 46 of the 65 generalization failures. The instruction asks the robot to close the laptop and place it upright in the rack. It leaves the choice of edge unspecified. The evaluator requires the \textbf{opening edge down and the hinge up}. The vector from the opening edge to the hinge must point less than $10^\circ$ away from the upward vertical.

The most common error we observed among failed upright placements was inserting the laptop hinge first. Flipping the laptop reverses this vector while preserving the upright silhouette (Figure~\ref{fig:failure_cases}a). A planner that knows the required orientation can locate the hinge before closing the lid, track it through the rotation and check which edge remains visible after release.

In 41 of the 46 failures, the headphones earned 20 points and the laptop earned none. The planner declared success in 38 of those 41 episodes. The score alone cannot distinguish reversed insertion from incomplete closure or seating. The same difficulty persisted across layouts. Storage failed on 22/25 standard and 24/25 randomized layouts, compared with 9/275 and 10/275 across the other 11 generalization tasks.

\paragraph{When did the planner stop?}
Of the 130 failed episodes, 128 reached the step limit. In 75 of these, the planner had already declared success. The host then held the robot until termination, consuming 22,980 of the 91,845 steps across all failures. Another 53 episodes reached the limit without a success declaration, and two cloth-folding episodes ended early. Storage and xylophone playing together account for 54 of the 75 premature declarations. They call for different checks before the planner hands control to the host.

\paragraph{What evidence establishes completion?}
Both bottle disposal and xylophone playing succeeded in 37/50 episodes. For bottle disposal, the evaluator credited three bottles in 11 failures (40 points each) and two bottles in the other two (25 points each). This accounts for the full 9.8-point difference in mean score (83.8 vs.\ 74.0). The planner can check the final count in the bin even when the table is empty (Figure~\ref{fig:failure_cases}b). On the xylophone, the planner declared success in all 13 failures. The evaluator requires eight ordered strikes with a lift between them. A zero score leaves open how many strikes registered. Verifying the sequence requires tracking contacts during play (Figure~\ref{fig:failure_cases}e).

\paragraph{When can geometry help?}
Reopening the egg holder or righting the box restores access, yet an object remains outside in both episodes (Figure~\ref{fig:failure_cases}\mbox{c--d}). Such disturbances call for a fresh estimate of the object and its destination. The six variants in Section~\ref{sec:active_stereo} cover 200/1,700 episodes (11.76\%) and 78/130 failures (60.00\%). The replays in Section~\ref{sec:stereo_replay} show how nearby obstacles and earlier observations affect grasp selection. Geometry can help locate the hinge. Knowing which edge belongs in the rack still requires task knowledge. Table~\ref{tab:cloud_scores} reports the stereo runs separately.

\begin{figure}[p]
\centering
\includegraphics[width=\linewidth,height=0.88\textheight,keepaspectratio]{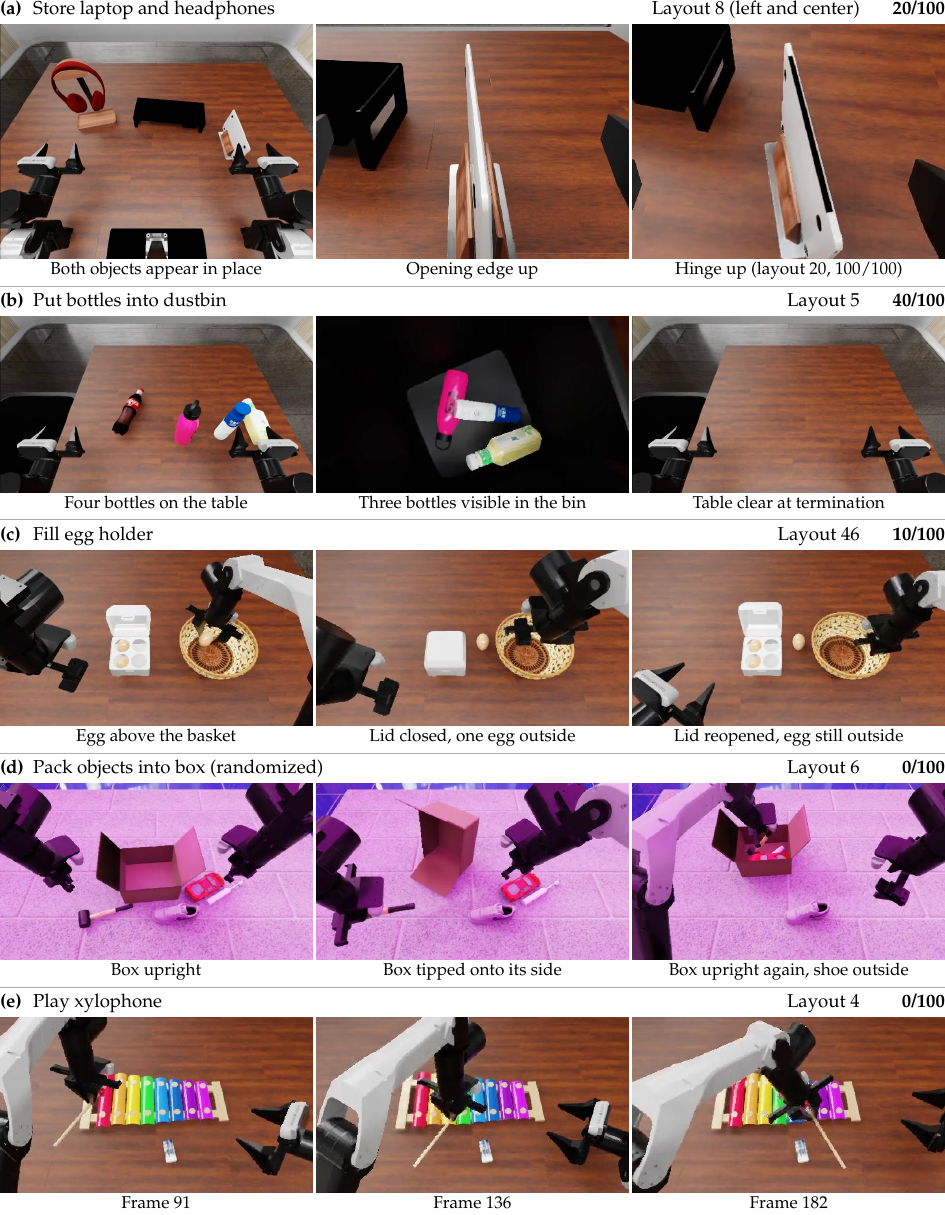}
\caption{\textbf{Five failures from the RoboDojo evaluation.} In (a), the overhead view hides which edge entered the rack. The wrist images show the white opening edge on top in the failed episode and the black hinge on top in a successful reference from layout~20. Rows (b)--(e) follow individual episodes in time. The scores refer to the full episodes.}
\label{fig:failure_cases}
\end{figure}

\end{document}